\documentclass[12pt, halfline, letterpaper]{ouparticle}

\usepackage[english]{babel}

\usepackage[colorlinks=true,citecolor=blue,linkcolor=blue,urlcolor=blue,hyperfootnotes=false]{hyperref}
\usepackage{natbib}

\usepackage[utf8]{inputenc}
\usepackage{lmodern}

\usepackage{authblk}
\usepackage{marvosym}
\usepackage{graphicx}
\usepackage{wasysym}
\usepackage{fontawesome}

\usepackage{xcolor,colortbl}

\usepackage{fancyhdr}
\usepackage{lastpage}

\fancypagestyle{front}{%
  \fancyhf{}
  
  \cfoot{\footnotesize \thepage\ of \pageref*{LastPage}}
}

\usepackage[bottom]{footmisc}

\usepackage{multirow}
\usepackage{longtable}
\usepackage{booktabs}

\usepackage{ragged2e}
\usepackage{upgreek}
\usepackage{breqn}

\newcommand{\groupmidrule}{\noalign{\nobreak\vskip\aboverulesep\hrule height\lightrulewidth\nobreak\vskip\belowrulesep}}

\makeatletter
\def\LT@makecaption#1#2#3{\LT@mcol\LT@cols c{\hbox to\z@{\hss\parbox[t]\LTcapwidth{\normalsize
  \sbox\@tempboxa{#1{#2: }#3}%
  \ifdim\wd\@tempboxa>\hsize #1{#2: }#3\else\hbox to\hsize{\hfil\box\@tempboxa\hfil}\fi
  \endgraf\vskip\dimexpr\baselineskip-9pt\relax}\hss}}}
\makeatother

\makeatletter
\def\l@subsection#1#2{\addvspace{8pt}\@dottedtocline{2}{0pt}{2.6em}{#1}{#2}}
\def\l@table#1#2{{\def\numberline##1{\hb@xt@\@tempdima{Table ##1\hfil}}\@dottedtocline{3}{2.6em}{5.6em}{#1}{#2}}}
\makeatother

\begin{document}
\addtocontents{toc}{\protect\setcounter{tocdepth}{-1}}

\title{Measuring Stochastic Events in a Press Archive with Local Open-Weight Models: Validation without Human Labels\thanks{This working paper is part of the project “Unpacking the Unpredictable: Using NLP and LLMs to Examine Cabinet Politics and Responses to Stochastic Events in Presidential Democracies”.}}

\author[1 2 3]{Bastián González-Bustamante\thanks{Associate Professor, Faculty of Administration and Economics, Universidad Diego Portales, Chile. Postdoctoral Researcher in Computational Social Science, Faculty of Governance and Global Affairs, Leiden University, Netherlands. Research Leader, Oxford Computational Political Science Group, University of Oxford, United Kingdom. {\faMapMarker} Wijnhaven, Turfmarkt 99, The Hague {\scriptsize 2511 DP}, {\large \Letter} \href{mailto:bastian.gonzalez.b@mail.udp.cl}{bastian.gonzalez.b@mail.udp.cl}, {\large \Letter}  \href{mailto:b.a.gonzalez.bustamante@fgga.leidenuniv.nl}{b.a.gonzalez.bustamante@fgga.leidenuniv.nl}, {\faHome} \href{https://bgonzalezbustamante.com}{https://bgonzalezbustamante.com}, {\scriptsize ORCID iD} \href{https://orcid.org/0000-0003-1510-6820}{https://orcid.org/0000-0003-1510-6820}.}}

\affil[1]{Universidad Diego Portales}
\affil[2]{Leiden University}
\affil[3]{Oxford Computational Political Science Group}

\abstract{Research on cabinet politics treats protests, economic crises, scandals and natural disasters as shocks that can destabilise governments, but comparable event histories for presidential democracies are scarce and costly to code by hand. This paper examines whether open-weight language models deployed locally can measure these events in a historical press archive, and how such measures can be validated before human labels exist. I used one model to code 4,823 country-pages of the Latin American Weekly Report on Brazil, Venezuela, Costa Rica and Mexico (1980--2019), selected by a classifier that predicts calls for ministers' resignations. In addition, six models coded a sample of 240 pages, on which each model was compared with the consensus of the other five in order to choose the deployed model and correct its country-year shares. The results show that the evidence depends on the event. The measure of economic crises has the strongest support: it is stable across prompt variants, tracks recession years and rises}

\newcommand{\abstractcont}{in all five documented crises, although its agreement with the consensus (F1 = 0.62) falls short of the 0.7 criterion. Protests and scandals pass two of the four checks each, and the external check of scandals is partly circular. Natural disasters are too rare in these pages to be compared with the consensus, and their measure misses most of the documented episodes. The paper contributes a design in which one consensus of local models serves to choose, evaluate and correct a measure, and four checks show, event by event, how much evidence stands behind it. These checks do not establish accuracy, so the measures still need human coding before they enter substantive models.}

\date{{\normalsize December 2026}}

\maketitle

{\quotation \noindent \small \abstractcont \endquotation}

\centering{\small {\bfseries Keywords:} Large Language Models (LLMs); open-weight models; measurement validity; event data; cabinet politics; Latin America}
\justify

\section{Introduction}
\label{sec1}

Studies of government survival have long argued that cabinets fall or are reshuffled in response to events that are not under their control \citep[e.g.,][]{Browne1984, Diermeier2000, Laver1998}. In presidential democracies, the same reasoning has been applied to ministerial turnover, where protests, economic crises and scandals are expected to increase the risk that a minister leaves the cabinet \citep{Camerlo2015, GonzalezBustamante2023b, MartinezGallardo2014}. However, testing these expectations requires event histories that are comparable across countries and decades. Comparative data on cabinets are available for presidential democracies \citep{Camerlo2020} and worldwide \citep{Nyrup2020}, and recent work adds advisers and senior civil servants, mainly in Europe \citep{MeyerSahling2027} but also in Chile \citep{GonzalezBustamante2027}. In the case of the events, some have dedicated sources, such as the Emergency Events Database (EM-DAT) for natural disasters \citep{Delforge2025} and the World Development Indicators for macroeconomic conditions \citep{WorldBank2026}. These sources record events by type and with different coverage rules, while the question of how cabinets respond requires event histories built with one instrument for all event types, at a resolution that can be matched to minister-level panels.

A large share of the relevant information exists in specialised press archives, which report political and economic events week by week for several decades. In this context, generative Large Language Models (LLMs) make it possible to code such archives at a scale that hand coding cannot reach \citep{GonzalezBustamante2024, Grimmer2013, Halterman2026, Weber2023}, and they have matched or exceeded crowd workers on a number of annotation tasks \citep{Gilardi2023}. Open-weight models deployed locally add two properties that matter for research with licensed material: the text never leaves the researcher's machine, and the exact model version can be fixed and reused \citep{Barrie2026b, Spirling2023}. However, the main obstacle is not computation but validation. Human coding of a gold standard is slow, and political scientists increasingly face the question of how to evaluate model annotations when expert labels are not yet available or are themselves uncertain \citep{Bisbee2025}.

The approach taken here draws on two strategies. On the one hand, design-based approaches correct downstream estimates with a random subsample coded by experts \citep{Egami2024}; this paper keeps their correction logic but replaces the expert labels, which this stage of a project lacks, with a consensus of models, at the cost of measuring agreement rather than accuracy. On the other hand, recent work asks how to evaluate models when human coding cannot serve as the gold standard \citep{Bisbee2025}. In this paper, the provisional reference is estimated with the Competence-Weighted Consensus Distribution \citep[CWCD;][]{OCPSG2026CWCD}, an extension of Multi-Annotator Competence Estimation \citep[MACE;][]{Hovy2013}. CWCD treats each model as an annotator, estimates its competence from its pattern of agreement with the others, without human labels, and gives more weight in the consensus to the more competent models. I use this reference within the report, diagnose and propagate structure of \cite{GonzalezBustamante2026RDP}, and the paper states what it can and cannot show.

This working paper addresses the validation question for one concrete measurement task: {\itshape How can stochastic events in a historical press archive be measured with local open-weight models, and validated, before human labels exist?} A locally deployed model coded 4,823 country-pages of the Latin American Weekly Report (LAWR) on Brazil, Venezuela, Costa Rica and Mexico between 1980 and 2019 for four events (i.e., protests, economic crises, scandals and natural disasters), using a codebook checked on a separate development sample. The pages are those that a classifier developed in earlier work \citep{GonzalezBustamante2023a, GonzalezBustamante2026SSCR} predicts to report a call for a minister's resignation, so the quantity measured is the share of pages with a predicted call that report a recent event.

This set of pages, the frame of the study, suits a first measurement study, but it is a threat to models of ministerial turnover, and the measures are validated at the country-year level rather than at the monthly resolution of those models. Six open-weight models coded a stratified reference sample, and their competence-weighted consensus served as a leave-one-out silver standard, that is, each model was compared with the consensus of the other five. This silver standard was then used to choose the model deployed on the full frame, to estimate its error rates against that consensus and to propagate them into the country-year shares, which therefore estimate what the consensus would code rather than the true share.

The paper makes three contributions. First, it documents a design in which one leave-one-out consensus of local open-weight models does three jobs (i.e., choosing the deployed model, estimating its error rates against that consensus and correcting the country-year shares), with explicit rules for when the correction is identified. This goes beyond its two building blocks, since the demonstrations of \cite{GonzalezBustamante2026RDP} take an existing silver standard as given, and CWCD estimates a consensus among annotators but does not evaluate a measurement pipeline. Second, it combines four kinds of evidence that do not require human labels (i.e., prompt stability, silver-standard agreement, convergent and discriminant correlations with external data and a check against documented episodes), each with a stated pass criterion, and the last two are also compared with a keyword baseline. Finally, it shows where this approach succeeds and where it does not: the measure of economic crises passes every check except agreement with the silver standard, protests and scandals pass two of four, and natural disasters, too rare in the frame to be evaluated against the silver standard, track EM-DAT but register at most two of five documented disasters.

In the next section, I present the substantive motivation and the four types of events. Then, the methods section describes the data (i.e., the archive, the frame and the samples), the measurement (i.e., the codebook, the model panel and the analysis rules) and the validation design with its criteria. Subsequently, I report the results. Finally, I discuss the limitations of a silver standard and of the frame, and the steps needed before the measures are used in models of ministerial turnover.

\section{Stochastic Events and Cabinet Politics}
\label{sec2}

The events approach to cabinet stability distinguishes between attributes of governments that shape their expected survival and events that arrive unexpectedly and change the bargaining environment \citep{Browne1984, Browne1986, Laver1998}. \cite{Diermeier2000} formalised this idea by modelling terminations as the result of critical events whose arrival is random but whose consequences depend on the government's position. Related work links economic trends to government survival \citep{Warwick1992} and examines cabinet reshuffles, in which the removal of individual ministers can serve as a response to bad news or poor performance \citep{Helms2024}, and cabinet change as an instrument of the leader's own survival \citep{QuirozFlores2011}.

In presidential systems, ministers serve at the president's discretion and the cabinet does not depend on legislative confidence, which makes ministerial turnover a flexible instrument for managing crises \citep{AmorimNeto2006, MartinezGallardo2014}. \cite{Camerlo2015} examined how critical events and the electoral calendar shape ministerial exits in Latin America, while related work links scandals and economic conditions to presidential approval \citep{Carlin2015} and to the wave of presidential crises since the 1990s \citep{PerezLinan2007}. The termination of ministers who face calls for their resignation can also serve the president as a signal to the electorate, a blame-shifting dynamic that operates in coalition governments \citep{GonzalezBustamante2026POQ}. The argument of the broader project to which this working paper belongs is that stochastic events are not critical in themselves; whether they destabilise a cabinet depends on institutional factors and, above all, on the president's strategy \citep{GonzalezBustamante2023a, GonzalezBustamante2023b}.

Testing this argument requires a measure of when such events occur. I focus on four types of events that recur in this literature, namely protests \citep{Camerlo2015, PerezLinan2007}, economic crises \citep{Warwick1992}, scandals \citep{Carlin2015, GonzalezBustamante2026POQ} and natural disasters \citep{QuirozFlores2013}. The \hyperref[sec3.2.1]{codebook} defines them as follows: protests are collective action by civilians outside institutional channels; economic crises are acute economic distress reported as a crisis or shock; scandals are public allegations of wrongdoing involving the government side, including the legislators of the governing coalition and technological accidents with alleged government negligence; and natural disasters are natural hazards that affect the country. I use the term stochastic for events whose timing the government does not control, although some of them, scandals above all, are partly endogenous to its conduct. The four countries (i.e., Brazil, Venezuela, Costa Rica and Mexico) serve as a proof of concept that combines large and small presidential democracies with different party systems and histories of crisis, and they also differ in the number of frame pages, from a median of 12 a year in Costa Rica to 51 in Brazil (\hyperref[TAB1]{\textcolor{blue}{Table} \ref*{TAB1}}).

\section{Methods}
\label{sec3}

\subsection{Data}
\label{sec3.1}

\subsubsection{The Latin American Weekly Report}
\label{sec3.1.1}

LAWR is a weekly newsletter on Latin American politics and economics, published in London. It appeared throughout the period studied, although fewer reports were published in 1997 \citep{GonzalezBustamante2026SSCR}, and each issue contains several pages with short stories on different countries. These properties make it a suitable source for long event histories, although its selection of stories reflects editorial judgements about newsworthiness, which I address in the \hyperref[sec5]{discussion}. The pages used here are the optical character recognition (OCR) text of scanned issues, produced for the dataset on ministerial turnover and resignation calls of \cite{GonzalezBustamante2026SSCR}, so they contain recognition errors and fragments of neighbouring columns.

I used as the frame the set of LAWR pages that the resignation-call classifier \citep{GonzalezBustamante2023a, GonzalezBustamante2026SSCR} assigned to each of the four countries within their observation windows, between 1980 and 2019, which are those of the resulting dataset and include years before the democratic transition in some countries (e.g., Mexico before 2000). In that pipeline, a page was assigned to a country when it named the country, fell within the country's observation window and received an ensemble probability of at least 0.6 of reporting a call for a minister's resignation; a page assigned to two or more countries enters the frame once for each, so the unit is a country-page. Therefore, the frame is not the whole archive but the pages that name a country and carry a predicted resignation call, and the shares measured below are shares of these pages. The prediction refers to the whole page, so the call may be about a minister of another country named on it.

After I excluded 47 pages from before 1980, which come from a different source, the frame has 4,823 country-pages from 3,385 physical pages, and 52\% of the country-pages lie on pages assigned to two or more countries (\hyperref[TAB1]{\textcolor{blue}{Table} \ref*{TAB1}}). The frame holds a single physical page from 1997, and Venezuela has only two pages in 2019, so the country-year series leave out 1997 and Venezuela's 2019, which leaves 147 country-years. Costa Rica has the fewest pages (a median of 12 per year).

\begin{table}[!h] \centering \small
  \caption{Frame and Samples by Country}
  \label{TAB1}
\begin{tabular}{lcrrrrrrr}
\\[-1.8ex] \toprule \\[-1.8ex]
Country & Years & Pages & \multicolumn{1}{p{1.4cm}}{\centering Years with pages} & \multicolumn{1}{p{1.4cm}}{\centering Pages per year} & \multicolumn{1}{p{1.4cm}}{\centering Words per page} & Dev & Reference & Weights \\
\midrule
Brazil & 1985--2018 & 1,707 & 34 & 51 & 824 & 10 & 60 & 23.8--30.5 \\
Venezuela & 1980--2019 & 1,244 & 40 & 29 & 814 & 10 & 60 & 19.9--21.4 \\
Costa Rica & 1980--2018 & 454 & 38 & 12 & 803 & 10 & 60 & 6.9--8.6 \\
Mexico & 1980--2018 & 1,418 & 38 & 39 & 903 & 10 & 60 & 22.3--26.4 \\
\midrule
Total & 1980--2019 & 4,823 & 150 & 31 & 850 & 40 & 240 &  \\
\bottomrule
\end{tabular}
\justify{\footnotesize {\itshape Note.} The frame holds the LAWR pages that name each country and that the resignation-call classifier of \cite{GonzalezBustamante2026SSCR} predicts to report a call for a minister's resignation (1980--2019). The 4,823 country-pages come from 3,385 physical pages, and 52\% of them lie on pages assigned to two or more countries. Pages per year and words per page are medians. The country-year series leave out 1997, when LAWR published fewer reports and the frame holds a single page \citep{GonzalezBustamante2026SSCR}, and the partial year 2019 in Venezuela, which leaves 147 country-years. The dev and reference samples are stratified by country and decade from disjoint hash partitions; weights are $N_h/n_h$.}
\end{table}

\subsubsection{Samples}
\label{sec3.1.2}

I drew two probability samples from the frame, following the design-based approach to validation in \cite{GonzalezBustamante2026RDP} and \cite{TomasValiente2026}. First, every country-page was assigned to a development or a test partition by a hash of its identifier, with about one page in ten in the development partition, so that the two partitions are disjoint and the assignment can be reproduced. Then, within each country and decade, pages were ranked by a seeded hash and the first $n_h$ were taken, which is equivalent to a simple random sample without replacement in each stratum. The development sample has 10 pages per country and was used only to check the codebook.

The reference sample has 60 pages per country from the test partition, with five pages per decade and the remaining pages allocated in proportion to the number of frame pages above five in each decade (largest remainder), and every page carries the weight $N_h / n_h$, where $N_h$ is the number of frame pages in stratum $h$. Since the hash partition is as-if random, the frame counts serve as the stratum sizes of the test partition. With these weights, the agreement scores reported below estimate quantities for the frame rather than for the sample.

In addition, the reference sample contains two nested subsets, taken as the first pages of each country's sample in a second seeded hash order: 15 pages per country for the prompt variants and, among them, the first 10 pages per country for repeated runs. The stability measures computed on these subsets are unweighted. Two of the 280 sampled pages have no page image in the archive, which does not affect the coding, because the models read the OCR text.

\subsection{Measurement Design}
\label{sec3.2}

\subsubsection{Codebook and Items}
\label{sec3.2.1}

The unit of coding is a country-page, that is, one LAWR page read with respect to one target country. Each country-page receives five items with three ordered levels (\hyperref[TAB2]{\textcolor{blue}{Table} \ref*{TAB2}}). The first item is a relevance gate, which records whether at least one story on the page is mainly about the country's domestic affairs, the country appears only in external stories, or the page does not cover it. The other four items record whether the page reports a recent event of each type, refers to one only as background, a past event, a threat or a forecast, or does not refer to one.

\begin{table}[!h] \centering \small \setlength{\tabcolsep}{4pt}
  \caption{Items and Levels of the Codebook}
  \label{TAB2}
\begin{tabular}{@{}llm{8.4cm}@{}}
\\[-1.8ex] \toprule \\[-1.8ex]
Item & Levels (low to high) & What counts at the top level \\
\midrule
Relevance (R) & none, external, domestic & At least one story mainly about the country's domestic affairs; events are counted only on pages not coded “none” \\
\addlinespace[3pt]
Protest (P) & none, mention, event & Civilian collective action outside institutional channels; armed insurgency, coups and parliamentary opposition excluded \\
\addlinespace[3pt]
Economic crisis (E) & none, mention, event & Acute distress framed as a crisis or shock; routine economic news excluded \\
\addlinespace[3pt]
Scandal (S) & none, mention, event & Alleged wrongdoing on the government side, legislators of the governing coalition included; technological accidents with alleged negligence also count \\
\addlinespace[3pt]
Natural disaster (D) & none, mention, event & Natural hazards only; epidemics and technological accidents excluded \\
\bottomrule
\end{tabular}
\justify{\footnotesize {\itshape Note.} The binary indicator of each item is its top level. An event must be recent, that is, within about three months before the issue date or still ongoing. The scope decisions behind these definitions (D1 to D6) are explained in the text, and the full definitions are in \hyperref[secA.1]{\textcolor{blue}{Appendix}~\ref*{secA.1}}.}
\end{table}

I wrote the definitions for this project without example pages, which keeps copyrighted text out of the prompts and avoids anchoring the models on particular cases. In addition, the codebook records six scope decisions (D1 to D6). The first three set the limits of the events. Scandals include only allegations against the government side (i.e., the president, ministers, senior officials, state agencies, and the governing party or coalition with its legislators), because opposition scandals do not bear on the president's management of the cabinet. The item covers abuse of power, human-rights abuses and personal misconduct as well as corruption (D1). Epidemics are excluded from natural disasters (D2). Technological accidents are also excluded from natural disasters, and they are counted as scandals only when government negligence or wrongdoing is alleged (D3).

The other three decisions concern the coding as a whole. “Recent” means within about three months before the issue date or still ongoing (D4), which is close to the monthly resolution of the minister-month panels for which the measures are intended. The codebook has no item on the links between an event and the cabinet (D5), so the measures record whether an event is reported and not whether it affected the cabinet. Finally, the codebook defines a keyword top-up of the reference sample for items with few positive pages (D6), that is, additional pages selected with fixed keyword lists. I did not use these additional pages in this paper.

The country-year share of an item is the number of frame pages coded as reporting a recent event, divided by all frame pages of that country-year. In this way, it measures how often the pages with a predicted resignation call report an event; pages that the model codes as irrelevant to the target country count as pages without events, which keeps the denominator the same for every item.

\subsubsection{Model Panel, Inference and Prompt Variants}
\label{sec3.2.2}

I used a panel of six open-weight models of different sizes and developers, deployed locally with Ollama 0.40.7 on one workstation:\footnote{An Intel Core i9-14900K processor with 64 GB of RAM and an NVIDIA GeForce RTX 4070 SUPER with 12 GB of memory.} Gemma 4 (31B), Granite 4.2 (8B), Mistral Small 3.2 (24B), GPT-OSS (20B), Nemotron 3 Nano (30B) and Qwen3.6 (35B). Each model was pinned to the digest of its weights, which was checked at the start and end of every run (Appendix \hyperref[TABA5]{\textcolor{blue}{Table} \ref*{TABA5}}). All calls used temperature 0, a fixed seed and a context of 8,192 tokens, and the same seed (20261106) also fixed the hash samples, the consensus estimation and every bootstrap. Five models answered under a JSON schema that restricts the output to the option letters, with a cap of 16 output tokens (1,024 for GPT-OSS, whose reasoning cannot be disabled), while Qwen3.6 answered in a prefilled assistant turn with a cap of four tokens.

Each call combined a system prompt with every definition and a user turn with the target country, the issue date, the page text and one question with three lettered options (\hyperref[secA.1]{\textcolor{blue}{Appendix}~\ref*{secA.1}}). The page comes before the question, so the five calls on one page share a prefix that the server can cache. The letter the model returns is mapped to a level through the option order of the prompt variant, and the probabilities of the three options are read from the log-probabilities of the answer token. I recorded answers without a valid letter as invalid and did not replace them. In the case of Qwen3.6, Ollama returns log-probabilities only for the first generated token, so I treated its option probabilities as one-hot in the consensus.

In order to assess sensitivity to the wording and the order of the options, I wrote three versions of each prompt. P0 is the canonical wording. P1 paraphrases every definition and question while keeping the order of the options, and P2 keeps the canonical wording but reverses the options and reassigns the letters, which exposes letter and position bias \citep{Barrie2026a, Baumann2025}. Every prompt is hashed (Appendix \hyperref[TABA1]{\textcolor{blue}{Table} \ref*{TABA1}}). Finally, the full frame was coded with P0 only.

\subsubsection{Analysis Rules}
\label{sec3.2.4}

The development runs were used only to check the codebook. They showed differences between models (one model coded events liberally, and two almost never coded a page as irrelevant), but 40 pages without human labels give no basis for rewording the prompts, so the prompts were not changed. The analysis follows three rules. Rule 1 counts an event only when the same classifier codes the page as relevant to the target country (domestic or external, that is, not “none”), because a page that does not cover the country cannot report an event in it, and using the same classifier keeps each event code consistent with its gate. Rule 2 uses a plurality vote instead of the competence-weighted consensus as the primary silver reference for any item on which every model's estimated competence is below 0.2, because competences that low mean that the consensus treats every model as close to guessing, which happens when almost all labels are “none”. Rule 3 keeps all six models in the panel, so that leave-one-out scores report each model's bias rather than removing it.

\looseness=-1 The model deployed on the full frame is chosen by a deployment rule: the highest mean F1-score against the silver standard over the four event items, among the models with less than 1\% of invalid answers and at least 0.9 agreement between the P0 and P2 binary codes, with ties going to the faster model. Natural disasters, whose F1-score is not estimable, enter the mean as zero for every model, which leaves the ranking unchanged. Two further rules, on the correction of the shares and on the known-episodes check, are introduced with each procedure.

\subsection{Validation without Human Labels}
\label{sec3.3}

The validation follows the report, diagnose and propagate structure proposed by \cite{GonzalezBustamante2026RDP} for machine-learning and LLM classifiers in political science, applied here without human labels. In this sense, it does not establish the accuracy of the measures, which requires expert coding, but it provides four kinds of evidence on their reliability and validity \citep{Adcock2001, Birkenmaier2024}. These are not independent: the silver standard enters both the agreement scores and the correction, and the convergent and episode checks use the same series. In addition, they bear on different properties. Silver agreement and the sensitivity of the correction to the reference bear on the levels of the shares, while the convergent and episode checks bear on the ordering of country-years. Before clipping, the correction is an increasing affine map of the naïve share and leaves that ordering unchanged; clipping, however, ties at zero every country-year whose naïve share is below the false-positive rate (and one scandal country-year at one), so the rank-based checks use the estimate before clipping.

\subsubsection{Report: Output Quality and Stability}
\label{sec3.3.1}

\looseness=-1 Each model coded the 240 reference pages with P0 (1,200 calls), the repeat subset twice more with P0 (400 calls), and the variant subset with P1 and P2 (600 calls), for a total of 2,200 calls per model. Then, I report the share of invalid answers, the time per call and three measures of stability: agreement between repeated P0 runs, between P0 and the paraphrase P1, and between P0 and the reversed options of P2. Agreement is reported on the three levels and on the binary indicator, which is the top level of each item, and, by item, as Cohen's $\upkappa$ for the binary indicator, which corrects for the agreement that rare positives produce by chance, with 95\% intervals from 1,000 bootstrap draws of the compared pages within country. Agreement between models is measured with Krippendorff's ordinal $\upalpha$ \citep{Krippendorff2019}.

\subsubsection{Diagnose: A Leave-One-Out Silver Standard}
\label{sec3.3.2}

Without human labels, I used the consensus of the other five models as the reference for each model. I estimated this consensus with CWCD \citep{OCPSG2026CWCD}, a soft-label extension of MACE \citep{Hovy2013} that estimates the competence of each annotator from patterns of agreement and combines the annotators' probability distributions into a consensus distribution weighted by competence. The consensus is re-estimated for each left-out model. The silver label of a page is the level with the highest consensus probability, and the silver positive is that label at the top level, gated by the consensus relevance code (rule 1). The estimation is seeded and deterministic, with version 0.1.0 (beta release) of the CWCD package, 10 restarts of 50 iterations and prior hyperparameters of 0.5.

Leaving the evaluated model out of its own reference avoids rewarding a model for agreeing with itself, which would happen if the consensus included the model being scored. I then computed design-weighted precision, recall, F1-score and specificity for each model and item, with 95\% intervals from 1,000 bootstrap draws in which pages are resampled within strata. Since the reference is a consensus of other models, these scores measure agreement with the silver standard and not accuracy. Their main use is comparative (which model to deploy) and corrective (the misclassification rates used in the next step).

\subsubsection{Propagate: Correcting Country-Year Shares}
\label{sec3.3.3}

In this case, the quantity of interest is the share of frame pages in a country-year that report an event of each type. A naïve share is biased when the classifier's sensitivity and specificity differ from one \citep{Egami2024, Hopkins2010}. For each item, I estimated the deployed model's misclassification matrix against the silver standard on the reference pages, with design weights, and corrected each naïve share $\hat{p}$ by solving a least-squares problem on the probability simplex, as in \cite{GonzalezBustamante2026RDP}. For two classes, its solution is the clipped estimator of \cite{Rogan1978}:

\phantomsection
\begin{dmath} \label{EQ1}
\hat{\uppi} = \min\left\{1, \max\left\{0, \frac{\hat{p} - \widehat{\mathrm{FPR}}}{\widehat{\mathrm{Se}} - \widehat{\mathrm{FPR}}}\right\}\right\}
\end{dmath}

\noindent where $\widehat{\mathrm{Se}}$ is the estimated sensitivity and $\widehat{\mathrm{FPR}}$ the false-positive rate (one minus specificity). Since both rates are estimated against the silver standard, the corrected share estimates the share of pages that the consensus of the other five models would code as reporting an event, not the true share. The correction removes the deployed model's own departures from that consensus under the assumption that, given the consensus code, its errors do not depend on the country or the year; it cannot remove errors that all models share, which are plausible because all six read the same prompt. The results show how the corrected levels change with two other references, the consensus of all six models and the plurality vote.

Uncertainty is propagated by 500 joint draws. Each draw resamples the reference pages within strata, which re-estimates the misclassification matrix, and draws the naïve share of each country-year from its Jeffreys posterior, Beta($e + 0.5$, $n - e + 0.5$) for $e$ event pages among $n$, which reflects how few pages some country-years have, including those with no coded event. The corrected share of every country-year is computed in each draw, and the episode comparisons of the known-episodes check are computed from the same draws. These intervals, like those of the leave-one-out scores, condition on the silver labels, since the consensus is not re-estimated within the draws.

Rule 4 applies the correction only where it is identified. Following \cite{Rogan1978}, a classifier can only be corrected when it detects the event better than chance, that is, when its sensitivity exceeds its false-positive rate; in addition, I required at least 10 positive pages in the silver standard, so that both rates rest on more than a handful of cases. The rule is checked on the point estimates, and \hyperref[TAB4]{\textcolor{blue}{Table} \ref*{TAB4}} reports the interval of $\widehat{\mathrm{Se}} - \widehat{\mathrm{FPR}}$. The natural disaster item fails both conditions, since its silver standard has a single positive page, which the deployed model does not code as an event, so its estimated sensitivity is zero. With a sensitivity below the false-positive rate, \hyperref[EQ1]{\textcolor{blue}{Equation} \ref*{EQ1}} would reverse the ordering of the shares. Therefore, natural disasters are reported as naïve shares, with intervals from the page draws only.

\subsubsection{Convergent and Discriminant Validation and Known Episodes}
\label{sec3.3.4}

The convergent validation compares the country-year shares with external measures of the same events. Protests are compared with the number of protest events (root code 14 of the Conflict and Mediation Event Observations scheme, CAMEO) located in the country in the Global Database of Events, Language, and Tone \citep[GDELT;][]{Leetaru2013},\footnote{\cite{Cisternas2026} also builds an indicator of critical events from GDELT, in order to examine how these events affect the appointment of expert commissions in Chile between 1990 and 2022.} with the share of protest events among all negative events, and with negative events directed at the government. Economic crises are compared with recession years and log inflation from the World Development Indicators \citep[WDI;][]{WorldBank2026}, and with negative events directed at the government in GDELT. Natural disasters are compared with the number of natural disasters, the number of major disasters (at least 100 deaths or 1\% of the population affected) and log deaths in EM-DAT \citep{Delforge2025}, excluding biological hazards. Scandals have no external measure for this period, so I used the resignation calls of the same dataset \citep{GonzalezBustamante2026SSCR}, aggregated as minister-months under a call and as new calls per year. This pairing is partly circular, because the frame itself was drawn from pages with predicted resignation calls.

In order to check that each series measures its own event and not general turmoil or a common trend, I also compared each series with one main measure of each other event (the non-matching measures in \hyperref[TAB5]{\textcolor{blue}{Table} \ref*{TAB5}}) and computed the correlations among the four series. These are the most direct measures available for the other events (log inflation for economic crises, the protest share of negative events for protests and EM-DAT counts for natural disasters), while resignation-call measures are not used as non-matching measures, because the frame is selected on predicted calls and every series is tied to them by construction.

I computed Spearman correlations within each country, in levels and in first differences of consecutive years, and pooled them as the mean of the Fisher-$z$ transformed coefficients weighted by the number of years minus three, so that a country with a short series weighs less, with 95\% intervals from a moving-block bootstrap over years (blocks of three) within each country. A country enters a pooled coefficient only with at least eight paired years. Appendix \hyperref[TABA12]{\textcolor{blue}{Table} \ref*{TABA12}} repeats the intervals with blocks of five years and reports the lowest and highest pooled coefficients when one country is left out.

For the corrected series, these correlations and the episode ranks below use the estimate of \hyperref[EQ1]{\textcolor{blue}{Equation} \ref*{EQ1}} before clipping, which has the same ranks as the naïve series. As a baseline, the same checks were run on a keyword series: the share of frame pages that contain at least one word from keyword lists defined in the codebook for a separate purpose (decision D6, a keyword top-up of the reference sample).

The known-episodes check asks whether the shares rise in years with well-documented events. I listed five documented episodes per event type across the four countries, chosen from the historical record rather than from the series as well-known episodes of each type, each with a dedicated encyclopaedic or news account (\hyperref[secA.5]{\textcolor{blue}{Appendix}~\ref*{secA.5}}). The list is uneven across countries, a limitation that I describe in the discussion. For each episode, I compared the mean share in the episode years with the mean in the country's other years and with the mean in the three years before and after (the local comparison), with intervals from the joint draws, and computed the mid-rank percentile of the episode's peak year within the country series, ranked on the estimate before clipping. An episode counts as a hit when this percentile is at least 0.75 (rule 5). The mid-rank percentile counts tied years as half, so that, in a series of mostly zeros, an episode year with a share of zero is not counted as a hit.

Since the peak of a longer episode reaches the top quartile by chance more often, I report beside each hit the chance probability for an episode of $k$ years, $1 - 0.75^{k}$. Finally, every item's series was scored on every item's episodes, so that a series that also rises in the episodes of other events can be detected.

\subsubsection{Criteria}
\label{sec3.3.5}

I summarise the evidence with one criterion per check. The silver-agreement check passes with an F1-score of at least 0.7, and the stability check with Cohen's $\upkappa$ of at least 0.7 under both P1 and P2 (partial under one). By analogy with the conventions for agreement coefficients, 0.7 sits just above the 0.667 that \cite{Krippendorff2019} accepts for tentative conclusions, although neither F1 nor $\upkappa$ is his $\upalpha$.

The convergent check passes when a matching measure has a positive pooled coefficient whose interval lies above zero, in levels or in first differences, and that exceeds every coefficient with a non-matching measure in the same transform. In this way, a series must track its own event more closely than the others, and the check is partial when the coefficient does not exceed them. The known-episodes check passes with at least twice the chance number of hits and a positive local difference in at least four of five episodes, so that hits must exceed what episode length alone produces, and it is partial with one of the two. The convergent criterion uses the interval because a correlation is read against zero, while the other criteria use point estimates: the episode criterion already sets the hits against their chance expectation, and the interval of every estimate is reported beside it.

\section{Results}
\label{sec4}

\subsection{Output Quality and Stability}
\label{sec4.1}

First, all six models completed their 2,200 reference calls without truncated answers, and five of them returned a valid letter in every call (\hyperref[TAB3]{\textcolor{blue}{Table} \ref*{TAB3}}). The exception is GPT-OSS, with 1.05\% of invalid answers, which places it just above the threshold of the deployment rule. Repeated runs with the canonical prompt are almost identical, with at least 98\% of identical binary codes for every model, which is expected at temperature 0 but confirms that the local deployment is reproducible.

\begin{table}[!h] \centering \small
  \caption{Output Quality and Stability on the Reference Pages}
  \label{TAB3}
\begin{tabular}{lrrrrrrr}
\\[-1.8ex] \toprule \\[-1.8ex]
Model & Invalid & \multicolumn{1}{p{1.3cm}}{\centering Seconds per call} & Repeat & \multicolumn{1}{p{1.3cm}}{\centering P1 binary} & \multicolumn{1}{p{1.3cm}}{\centering P1 level} & \multicolumn{1}{p{1.3cm}}{\centering P2 binary} & \multicolumn{1}{p{1.3cm}}{\centering P2 level} \\
\midrule
Gemma 4 (31B) & 0.00\% & 5.84 & 1.000 & 0.980 & 0.953 & 0.980 & 0.970 \\
Granite 4.2 (8B) & 0.00\% & 2.52 & 0.988 & 0.950 & 0.913 & 0.933 & 0.887 \\
Mistral Small 3.2 (24B) & 0.00\% & 3.80 & 0.993 & 0.933 & 0.880 & 0.970 & 0.927 \\
GPT-OSS (20B) & 1.05\% & 3.90 & 0.982 & 0.953 & 0.893 & 0.977 & 0.930 \\
Nemotron 3 Nano (30B) & 0.00\% & 4.50 & 1.000 & 0.907 & 0.823 & 0.927 & 0.823 \\
Qwen3.6 (35B) & 0.00\% & 3.81 & 1.000 & 0.967 & 0.940 & 0.920 & 0.867 \\
\bottomrule
\end{tabular}
\justify{\footnotesize {\itshape Note.} Invalid is the share of the 2,200 calls per model without a valid option letter. Repeat is the share of identical binary codes when the canonical prompt (P0) is run again on 40 pages (mean of two repeats and five items). P1 (paraphrased definitions) and P2 (options reversed) are compared with P0 on 60 pages, as the share of identical binary codes (top level against the rest) and of identical three-level codes, averaged over items.}
\end{table}

However, the prompt variants change more codes. Between 91\% and 98\% of the binary codes are unchanged under the paraphrase P1, and between 92\% and 98\% under the reversed options of P2, while agreement on the three levels is lower (from 0.82 to 0.97). Since the binary indicator separates the top level from the other two, codes that change level without changing the binary indicator move between “none” and “mention” (or between “none” and “external” for relevance). By item, the deployed model, Gemma 4, keeps its codes for relevance, protests and economic crises ($\upkappa$ between 0.88 and 1.00 under both variants), but less so for scandals ($\upkappa$ = 0.47 [$-$0.04, 0.88] under P1 and 0.73 [0.00, 1.00] under P2), and these coefficients rest on five positive pages among 60, so their intervals are wide (Appendix \hyperref[TABA6]{\textcolor{blue}{Table} \ref*{TABA6}}).

In addition, agreement across the six models is moderate, with ordinal $\upalpha$ between 0.37 for protests and 0.46 for economic crises (\hyperref[TAB4]{\textcolor{blue}{Table} \ref*{TAB4}}). The models also differ in how often they code an event: on the reference pages, the unweighted share of pages coded as reporting a scandal ranges from 0.08 for Qwen3.6 to 0.41 for Nemotron 3 Nano. These differences are the reason for a consensus that weights models by their estimated competence rather than counting them equally. The relevance gate also differs across models: as rule 1 uses it, the deployed model's gate agrees with the silver standard on 86\% of pages (sensitivity 0.85, specificity 0.92), while Granite 4.2 and Nemotron 3 Nano almost never code a page as irrelevant (specificity of 0.01 and 0.02), so the gate barely acts on their codes (Appendix \hyperref[TABA7]{\textcolor{blue}{Table} \ref*{TABA7}}).

\subsection[Agreement with the Silver Standard and the Deployment Choice]{Agreement with the Silver Standard\\ and the Deployment Choice}
\label{sec4.2}

\begin{figure}[!h]
\centering
\caption{Agreement with the Leave-One-Out Silver Standard on the Reference Pages}
\label{FIG1}
\vspace{2mm}
\includegraphics[width=\textwidth]{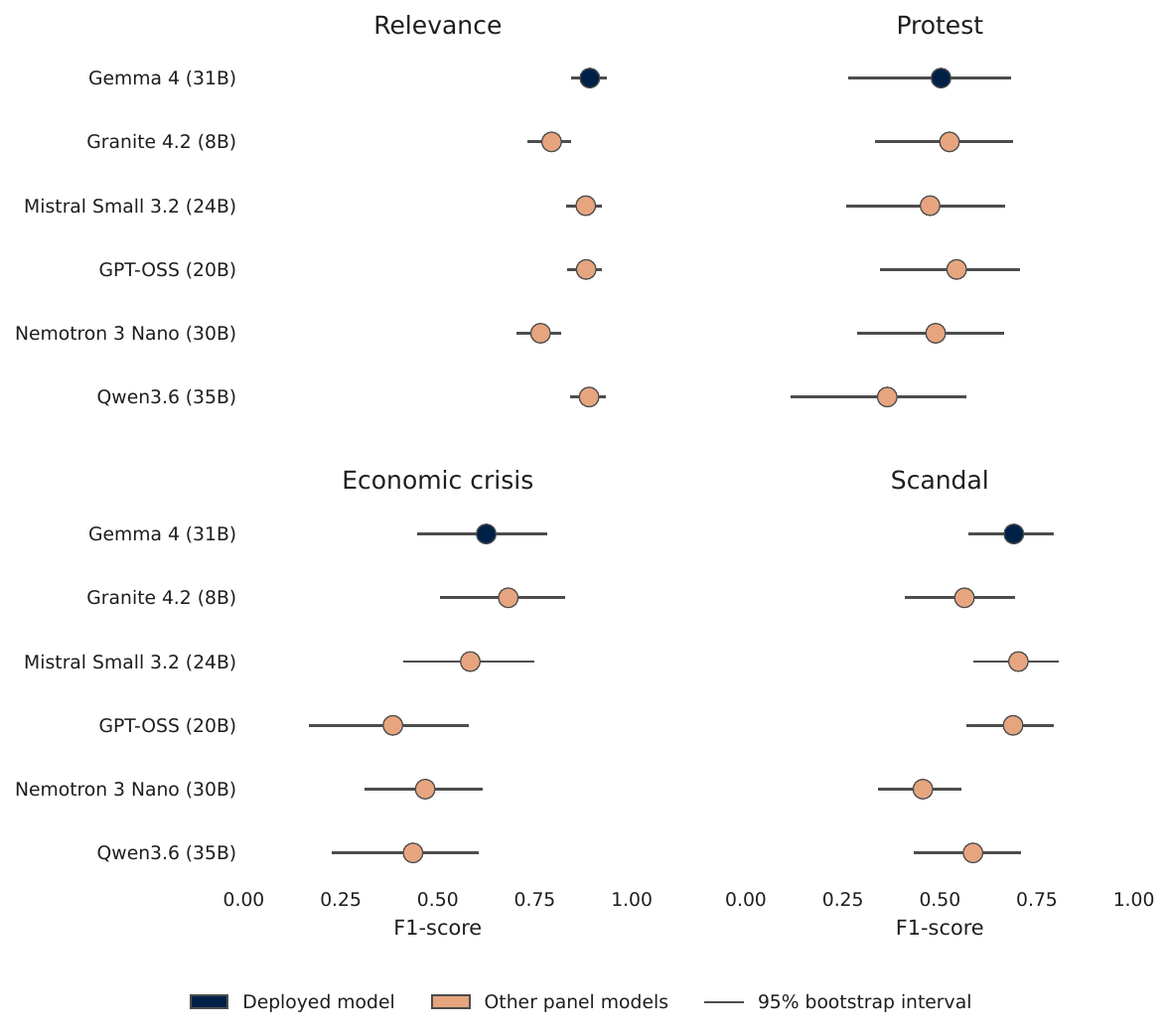}
\par\vspace{2mm}
\justify{\footnotesize {\itshape Note.} Design-weighted F1-score of each model against the consensus of the other five models (CWCD) on the 240 reference pages, with 95\% intervals from a stratified bootstrap. Event items count only on pages the model codes as relevant (rule 1). Natural disaster is omitted: its silver standard has at most one positive page.}
\end{figure}

\hyperref[FIG1]{\textcolor{blue}{Figure} \ref*{FIG1}} shows each model's F1-score against the consensus of the other five. Relevance is the easiest item, with F1-scores between 0.76 and 0.89, and the event items are harder. For scandals, F1-scores range from 0.46 to 0.70, for economic crises from 0.38 to 0.68, and for protests from 0.36 to 0.54, with wide intervals that reflect the small number of positive pages (between 20 and 52, depending on the model left out). The natural disaster item cannot be evaluated, because the plurality vote, which rule 2 selects because every model's competence is at most 0.02 on this item, well under the threshold of 0.2, finds at most one disaster among the 240 pages.

The deployment rule chose Gemma 4, with a mean F1-score of 0.455 over the four event items, ahead of Granite 4.2 (0.442) and Mistral Small 3.2 (0.440); GPT-OSS was not eligible because of its invalid answers (Appendix \hyperref[TABA2]{\textcolor{blue}{Table} \ref*{TABA2}}). The margin is within the noise of 240 pages: the difference from Granite 4.2 is 0.012 [$-$0.049, 0.071], and the deployed model has the higher mean in 65\% of paired bootstrap draws. It is relevant to note that the three leading models differ in their profile rather than in their level: Granite 4.2 has the highest recall for economic crises (0.89), while Gemma 4 and Mistral Small 3.2 are more balanced.

\hyperref[TAB4]{\textcolor{blue}{Table} \ref*{TAB4}} reports the deployed model's agreement in detail. Its F1-score is 0.89 for relevance, 0.69 for scandals, 0.62 for economic crises and 0.50 for protests. For protests, precision (0.68) is higher than recall (0.40), which means that the model codes fewer pages as protests than the consensus of the other models does, rather than more. The same pattern sets the size of the correction: sensitivity minus the false-positive rate is 0.38 for protests, so the correction multiplies differences between protest shares by about 2.7, against 1.6 for economic crises and 1.7 for scandals. The corrected levels also depend on the reference. With the plurality vote instead of the primary reference, the mean corrected share is 0.06 rather than 0.13 for protests and 0.13 rather than 0.19 for scandals, and with the consensus of all six models it is 0.12, 0.08 and 0.15 for protests, economic crises and scandals, against 0.13, 0.09 and 0.19 (Appendix \hyperref[TABA8]{\textcolor{blue}{Table} \ref*{TABA8}}). The ordering of country-years barely changes (rank correlations above 0.94, the lowest with the all-six consensus), and it can change only through clipping, so the choice of reference matters for the levels rather than for the ordering.

\begin{table}[!h] \centering \footnotesize
  \caption{Agreement of the Deployed Model with the Silver Standard}
  \label{TAB4}
\begin{tabular}{lllllll}
\\[-1.8ex] \toprule \\[-1.8ex]
Item & $\upalpha$ (panel) & Reference & \multicolumn{1}{p{1.6cm}}{\centering Silver positives} & Precision & Recall & \multicolumn{1}{p{1.6cm}}{\centering F1 [95\% CI]} \\
\midrule
Relevance & 0.44 & CWCD & 120 & 0.88 & 0.91 & 0.89 [0.85, 0.93] \\
Protest & 0.37 & CWCD & 25 & 0.68 & 0.40 & 0.50 [0.27, 0.68] \\
Economic crisis & 0.46 & CWCD & 23 & 0.57 & 0.69 & 0.62 [0.45, 0.78] \\
Scandal & 0.41 & CWCD & 49 & 0.73 & 0.65 & 0.69 [0.58, 0.79] \\
Natural disaster & 0.39 & Plurality & 1 & n.e. & n.e. & n.e. \\
\midrule
\addlinespace
Item & \multicolumn{1}{p{1.6cm}}{\centering Specificity} & \multicolumn{1}{p{1.6cm}}{\centering Se $-$ FPR [95\% CI]} & Corrected &  &  &  \\
\midrule
Relevance & 0.85 & 0.76 [0.68, 0.84] & n.a. &  &  &  \\
Protest & 0.98 & 0.38 [0.15, 0.58] & Yes &  &  &  \\
Economic crisis & 0.94 & 0.63 [0.42, 0.80] & Yes &  &  &  \\
Scandal & 0.93 & 0.59 [0.45, 0.72] & Yes &  &  &  \\
Natural disaster & 0.99 & $-$0.01 [$-$0.03, 0.50] & No &  &  &  \\
\bottomrule
\end{tabular}
\justify{\footnotesize {\itshape Note.} $\upalpha$ is Krippendorff's ordinal alpha across the six models on the 240 reference pages. The silver standard for Gemma 4 (31B) is the consensus of the other five models (leave-one-out); the reference type follows rule 2. Silver positives are unweighted page counts. Precision, recall, F1 and specificity are design-weighted, with intervals from 1,000 stratified bootstrap draws; n.e.\ means not estimable (one silver positive, which the model does not code as an event, so its sensitivity enters Se $-$ FPR as zero). Se $-$ FPR is sensitivity minus the false-positive rate, the denominator of \hyperref[EQ1]{\textcolor{blue}{Equation} \ref*{EQ1}}, with an interval from 500 draws. All intervals condition on the silver labels. The relevance row scores the domestic code against the rest; the gate as rule 1 uses it (not “none”) is scored in Appendix \hyperref[TABA7]{\textcolor{blue}{Table} \ref*{TABA7}}. Corrected marks the event items whose shares are corrected (rule 4); n.a.: no relevance share is estimated.}
\end{table}

\subsection{Country-Year Shares}
\label{sec4.3}

The deployed model coded the full frame in 24,115 calls, without invalid or truncated answers, over 38.9 hours and with 7.58 kWh of measured energy (Appendix \hyperref[TABA3]{\textcolor{blue}{Table} \ref*{TABA3}}). Of the frame pages, 51.0\% were coded as having at least one story mainly about the target country's domestic affairs, and the naïve event shares were 19.3\% for scandals, 9.7\% for economic crises, 7.4\% for protests and 1.5\% for natural disasters.

\begin{figure}[p]
\centering
\caption{Country-Year Event Shares from the Full-Frame Run}
\label{FIG2}
\vspace{2mm}
\includegraphics[width=0.97\linewidth]{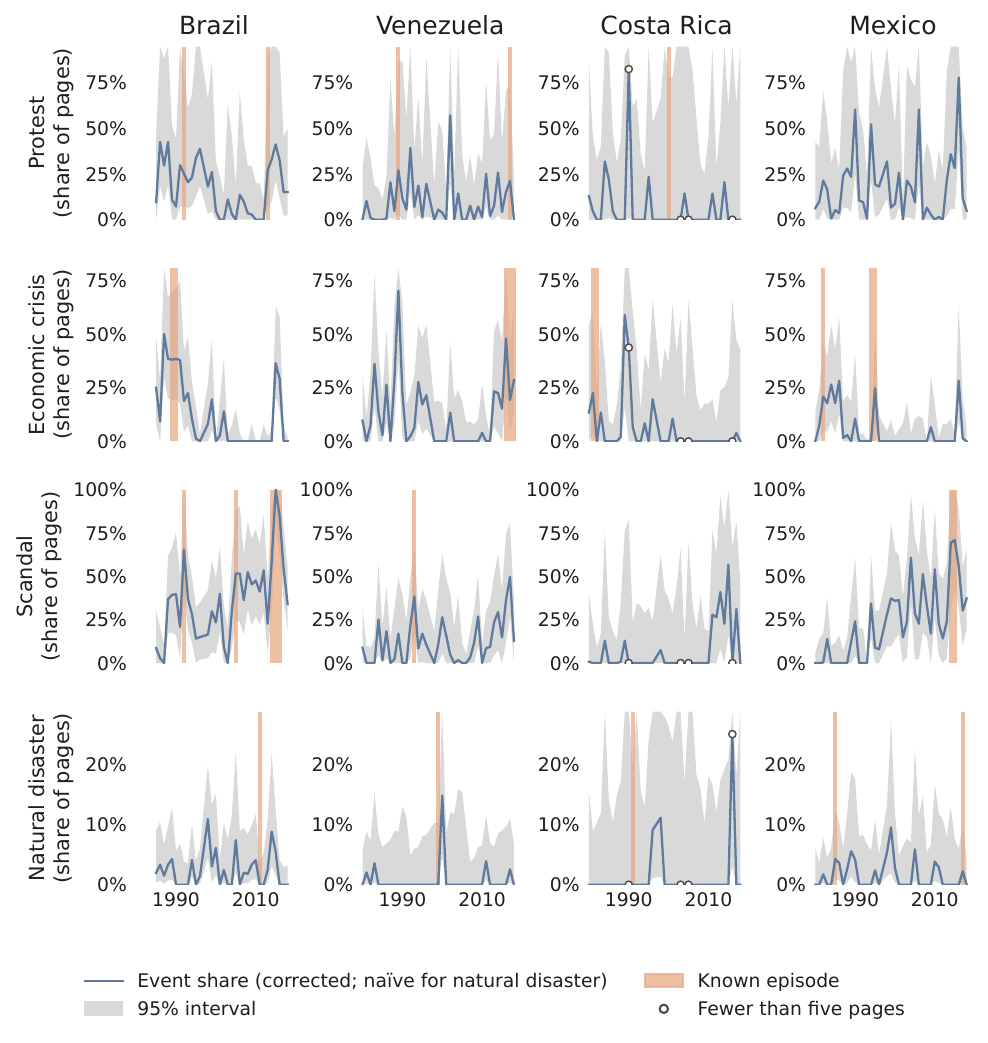}
\par\vspace{2mm}
\justify{\footnotesize {\itshape Note.} Share of frame pages coded as reporting a recent event in the target country by Gemma 4 (31B), counted only when the same model codes the page as relevant (rule 1). Protest, economic crisis and scandal are corrected for misclassification against the silver standard; natural disaster is the naïve share (rule 4). The 95\% intervals come from 500 draws that resample the reference pages and draw each country-year's share from its Jeffreys posterior given its pages (page draws only for natural disaster); they condition on the silver labels and are clipped at the top of each panel. Hollow markers show country-years with fewer than five pages. Shaded years are the known episodes in \hyperref[TAB6]{\textcolor{blue}{Table} \ref*{TAB6}}. Brazil starts in 1985; 1997 and Venezuela's 2019 are left out.}
\end{figure}

\hyperref[FIG2]{\textcolor{blue}{Figure} \ref*{FIG2}} shows the corrected shares by country and year. In general, the economic crisis series has its highest values in the 1980s and early 1990s, with a second peak in the mid-2010s in Venezuela (0.48 in 2016), Brazil (0.37 in 2015) and Mexico (0.28 in 2016, as high as in 1986), and the scandal series rises in Brazil and Mexico from the 2000s onwards. The Venezuelan and Brazilian peaks fall in recession years, while the Mexican one does not. The protest series is more irregular, and the correction amplifies its variation, because the model's low recall for protests implies a large correction factor. The intervals are wide wherever a country-year has few pages: four country-years, all in Costa Rica, have fewer than five, and the protest share of 0.82 in Costa Rica in 1990 rests on three pages, with an interval from 0.01 to 1.00. Country-years in which no page is coded as reporting an event also carry intervals, which widen as pages become fewer; in Costa Rica in 2000, for example, seven pages without a coded protest give an interval from 0.00 to 0.78. Therefore, the series should be read together with the number of pages per year, which is lowest in Costa Rica.

\subsection{Convergent and Discriminant Validation}
\label{sec4.4}

The economic crisis shares show the clearest convergent evidence (\hyperref[TAB5]{\textcolor{blue}{Table} \ref*{TAB5}}). Their pooled correlation with recession years is 0.41 [0.29, 0.55] in levels and 0.31 [0.12, 0.51] in first differences, while their correlations with the measures of protests and disasters are 0.04 and $-$0.16. Their correlation with log inflation is 0.61 [0.36, 0.71] in levels but close to zero in first differences (0.06, in the three countries with at least eight differences, since Venezuela's inflation series covers only 2009--2016), which suggests that the measure captures sustained periods of crisis rather than year-to-year changes in inflation. However, this level correlation is also consistent with a trend that the two series share, since inflation and the crisis series both fall from the 1980s to the 2000s; the recession pairing, which holds in first differences as well, is therefore the stronger evidence. The keyword series tracks inflation about as closely as the model series (0.65), but recession years much less closely (0.17).

On the other hand, the protest shares are almost uncorrelated with the number of GDELT protest events in levels, but I find a correlation of 0.35 [0.21, 0.48] in first differences and of 0.26 [0.11, 0.40] with the protest share of negative events in levels. The level pattern is consistent with the growth of GDELT's coverage over time, which inflates its counts in later decades; the same trend could explain the negative correlation between economic crises and GDELT events against the government ($-$0.36), since crises concentrate in the decades in which GDELT records the fewest events. The protest series also correlates with inflation (0.18 [$-$0.06, 0.35]) almost as strongly as with its matching measure in levels, so its discriminant evidence in levels is weak.

Natural disasters correlate with EM-DAT between 0.18 and 0.27 in levels, with intervals that exclude zero, and not with the measures of other events, while the keyword series for disasters is uncorrelated with EM-DAT. Scandals correlate with minister-months under a resignation call (0.21 [0.01, 0.34]) and less with new calls (0.14 [$-$0.02, 0.30]), a pairing that is partly circular and in which the keyword series does better (0.30 [0.07, 0.41]). This pass is also marginal: leaving out Venezuela gives 0.15 [$-$0.09, 0.30] and leaving out Costa Rica 0.21 [$-$0.07, 0.35], while leaving out Brazil or Mexico keeps the interval above zero. With blocks of five years in the bootstrap, its interval also includes zero ([$-$0.02, 0.27]), so the scandal pass does not survive this sensitivity check, although the convergent passes of the other three items do (Appendix \hyperref[TABA12]{\textcolor{blue}{Table} \ref*{TABA12}}). The negative correlation of scandals with inflation ($-$0.41) reflects the same shared trend in the opposite direction, since scandals rise in the decades in which inflation fell. Among the series themselves, no correlation has an interval that excludes zero, the largest being that between protests and economic crises (0.17 [$-$0.02, 0.31]; Appendix \hyperref[TABA9]{\textcolor{blue}{Table} \ref*{TABA9}}).

\begin{table}[p] \centering \footnotesize \setlength{\aboverulesep}{0.3ex} \setlength{\belowrulesep}{0.5ex} \setlength{\tabcolsep}{3pt}
  \caption{Convergent and Discriminant Validation: Spearman Correlations with External Country-Year Measures}
  \label{TAB5}
\begin{tabular}{@{}l>{\raggedright\arraybackslash}m{4.9cm}llrr@{}}
\\[-1.8ex] \toprule \\[-1.8ex]
Pairing & External measure & Level [95\% CI] & Change [95\% CI] & Keyword & Years \\
\midrule
\multicolumn{6}{c}{\textit{Protest}} \\
\midrule
\multirow{6}{*}[0.5\normalbaselineskip]{Matching} & GDELT protest events (CAMEO 14) & 0.01 [$-$0.17, 0.23] & 0.35 [0.21, 0.48] & $-$0.36 & 147 \\
 & GDELT protest share of negative events & 0.26 [0.11, 0.40] & 0.30 [0.14, 0.44] & 0.18 & 147 \\
 & GDELT negative events against the government & 0.00 [$-$0.18, 0.25] & 0.17 [0.00, 0.31] & $-$0.41 & 147 \\
\addlinespace[3pt]
\multirow{2}{*}{Non-matching} & Log(1 + inflation) (WDI) & 0.18 [$-$0.06, 0.35] & $-$0.06 [$-$0.25, 0.19] & 0.49 & 117 \\
 & EM-DAT natural disasters & $-$0.14 [$-$0.28, 0.07] & $-$0.08 [$-$0.26, 0.11] & $-$0.14 & 147 \\
\midrule
\multicolumn{6}{c}{\textit{Economic crisis}} \\
\midrule
\multirow{4}{*}{Matching} & Recession (WDI) & 0.41 [0.29, 0.55] & 0.31 [0.12, 0.51] & 0.17 & 147 \\
 & Log(1 + inflation) (WDI) & 0.61 [0.36, 0.71] & 0.06 [$-$0.18, 0.20] & 0.65 & 117 \\
 & GDELT negative events against the government & $-$0.36 [$-$0.57, $-$0.16] & $-$0.06 [$-$0.23, 0.11] & $-$0.59 & 147 \\
\addlinespace[3pt]
\multirow{3}{*}[0.5\normalbaselineskip]{Non-matching} & GDELT protest share of negative events & 0.04 [$-$0.14, 0.21] & 0.01 [$-$0.15, 0.21] & $-$0.06 & 147 \\
 & EM-DAT natural disasters & $-$0.16 [$-$0.31, 0.04] & 0.09 [$-$0.09, 0.22] & $-$0.09 & 147 \\
\midrule
\multicolumn{6}{c}{\textit{Scandal}} \\
\midrule
\multirow{3}{*}[0.5\normalbaselineskip]{Matching} & Minister-months under a resignation call & 0.21 [0.01, 0.34] & 0.06 [$-$0.13, 0.19] & 0.30 & 147 \\
 & New resignation calls & 0.14 [$-$0.02, 0.30] & 0.13 [$-$0.07, 0.29] & 0.06 & 147 \\
\addlinespace[3pt]
\multirow{4}{*}{Non-matching} & Log(1 + inflation) (WDI) & $-$0.41 [$-$0.58, $-$0.18] & 0.00 [$-$0.18, 0.23] & $-$0.63 & 117 \\
 & GDELT protest share of negative events & 0.04 [$-$0.15, 0.22] & $-$0.03 [$-$0.25, 0.16] & 0.13 & 147 \\
 & EM-DAT natural disasters & 0.01 [$-$0.18, 0.17] & $-$0.13 [$-$0.29, 0.08] & 0.15 & 147 \\
\midrule
\multicolumn{6}{c}{\textit{Natural disaster}} \\
\midrule
\multirow{4}{*}{Matching} & EM-DAT natural disasters & 0.22 [0.01, 0.39] & 0.22 [0.05, 0.39] & $-$0.04 & 147 \\
 & EM-DAT major natural disasters & 0.18 [0.05, 0.36] & 0.14 [$-$0.05, 0.31] & 0.04 & 147 \\
 & Log(1 + EM-DAT deaths) & 0.27 [0.11, 0.41] & 0.22 [0.09, 0.34] & 0.07 & 147 \\
\addlinespace[3pt]
\multirow{3}{*}{Non-matching} & Log(1 + inflation) (WDI) & $-$0.00 [$-$0.19, 0.19] & $-$0.11 [$-$0.29, 0.09] & 0.07 & 117 \\
 & GDELT protest share of negative events & $-$0.07 [$-$0.21, 0.11] & $-$0.08 [$-$0.26, 0.10] & $-$0.00 & 147 \\
\bottomrule
\end{tabular}
\justify{\footnotesize {\itshape Note.} Spearman correlations between the country-year share and the external measure, computed within each country and pooled as the mean of the Fisher-$z$ coefficients weighted by the number of years minus three. The correction is an increasing affine map of the naïve share before clipping, so the coefficients are those of the naïve series and of the unclipped corrected series alike (naïve for natural disaster, rule 4). Intervals come from a moving-block bootstrap over years (blocks of three) within each country, 500 draws. Change uses first differences of consecutive years. Keyword gives the level coefficient of the keyword baseline. Non-matching measures belong to other event types. A country enters a pooled coefficient with at least eight paired years. Years are country-years in levels; inflation is missing for 30 of Venezuela's 38 country-years (the WDI series used covers 2009--2016), so Venezuela, with seven differences, does not enter the change coefficients for inflation. The scandal pairing is partly circular, because the frame is drawn from pages with predicted resignation calls.}
\end{table}

\subsection{Known Episodes}
\label{sec4.5}

The known-episodes check gives the strongest evidence for economic crises and scandals (\hyperref[TAB6]{\textcolor{blue}{Table} \ref*{TAB6}}). All five economic crises and all five scandals fall in the top quartile of their country series, against 2.1 and 1.8 hits expected by chance, and every one of the 10 episodes is above the three years before and after it. For example, the scandal share in Brazil during the Lava Jato years (2014--2016) is 0.81, against 0.32 in other years, and the economic crisis share during the Brazilian hyperinflation (1989--1990) is 0.38, against 0.10. Once the uncertainty of the correction and of the page counts is propagated, the difference from other years has an interval that excludes zero for four of the five scandals and for two of the five economic crises, and the local difference for four scandals and one economic crisis. Most of this uncertainty comes from the page counts behind each country-year, which the correction amplifies by a factor of about 1.6 to 1.7; the uncertainty of the error rates widens the intervals only slightly, although it moves the difference interval of the 1982 Mexican crisis across zero.

{\footnotesize\setstretch{1} \setlength{\tabcolsep}{3pt}\setlength{\LTcapwidth}{\textwidth}\setlength{\LTleft}{0pt}\setlength{\LTright}{0pt}
\begin{longtable}{@{\extracolsep{\fill}}>{\raggedright\arraybackslash}p{1.7cm}>{\raggedright\arraybackslash}p{3.0cm}rr>{\raggedleft\arraybackslash}p{2.0cm}>{\raggedleft\arraybackslash}p{2.4cm}rlr}
\caption{Known-Episodes Check}\label{TAB6} \\
\toprule
\shortstack[l]{\smash[b]{Country}\\years} & Episode & \shortstack{\smash[b]{Episode}\\share} & \shortstack{Other\\years} & \shortstack{Difference\\{[95\% CI]}} & \shortstack{Local difference\\{[95\% CI]}} & Percentile & Hit & Chance \\
\midrule
\endfirsthead
\multicolumn{9}{r}{(continued)} \\
\toprule
\shortstack[l]{\smash[b]{Country}\\years} & Episode & \shortstack{\smash[b]{Episode}\\share} & \shortstack{Other\\years} & \shortstack{Difference\\{[95\% CI]}} & \shortstack{Local difference\\{[95\% CI]}} & Percentile & Hit & Chance \\
\midrule
\endhead
\endfoot
\bottomrule
\endlastfoot
\multicolumn{9}{c}{\textit{Protest}} \\*
\groupmidrule
Brazil\newline 1992 & Fora Collor (caras-pintadas) protests & 0.25 & 0.17 & 0.08\newline [$-$0.12, 0.42] & 0.04\newline [$-$0.21, 0.36] & 0.65 & No & 0.25 \\*
Venezuela\newline 1989 & Caracazo riots and looting & 0.27 & 0.09 & 0.18\newline [$-$0.10, 0.66] & 0.13\newline [$-$0.17, 0.59] & 0.93 & Yes & 0.25 \\*
Costa Rica\newline 2000 & Combo ICE protests and strikes & 0.00 & 0.06 & $-$0.06\newline [$-$0.27, 0.61] & 0.00\newline [$-$0.37, 0.54] & 0.37 & No & 0.25 \\*
Brazil\newline 2013 & June 2013 protests & 0.27 & 0.17 & 0.10\newline [$-$0.13, 0.50] & 0.09\newline [$-$0.14, 0.53] & 0.71 & No & 0.25 \\*
Venezuela\newline 2017 & Anti-government protests during the constitutional crisis & 0.21 & 0.09 & 0.12\newline [$-$0.11, 0.52] & 0.10\newline [$-$0.19, 0.53] & 0.85 & Yes & 0.25 \\*
\groupmidrule
 & \textit{Hits (chance); local intervals above zero} &  &  &  & 0/5 &  & 2/5 & 1.25 \\*
\midrule
\multicolumn{9}{c}{\textit{Economic crisis}} \\*
\groupmidrule
Costa Rica\newline 1981--1982 & Debt crisis and suspension of external debt service & 0.11 & 0.05 & 0.06\newline [$-$0.07, 0.22] & 0.05\newline [$-$0.12, 0.24] & 0.93 & Yes & 0.44 \\*
Mexico\newline 1982 & Debt crisis and payments moratorium & 0.21 & 0.05 & 0.16\newline [$-$0.01, 0.39] & 0.07\newline [$-$0.10, 0.29] & 0.88 & Yes & 0.25 \\*
Brazil\newline 1989--1990 & Hyperinflation and Collor Plan & 0.38 & 0.10 & 0.28\newline [0.13, 0.48] & 0.09\newline [$-$0.08, 0.28] & 0.94 & Yes & 0.44 \\*
Mexico\newline 1994--1995 & Tequila crisis (peso devaluation and recession) & 0.12 & 0.05 & 0.08\newline [$-$0.02, 0.19] & 0.12\newline [0.03, 0.25] & 0.91 & Yes & 0.44 \\*
Venezuela\newline 2016--2018 & Economic collapse and hyperinflation & 0.32 & 0.11 & 0.21\newline [0.08, 0.40] & 0.12\newline [$-$0.08, 0.32] & 0.96 & Yes & 0.58 \\*
\groupmidrule
 & \textit{Hits (chance); local intervals above zero} &  &  &  & 1/5 &  & 5/5 & 2.14 \\*
\midrule
\multicolumn{9}{c}{\textit{Scandal}} \\*
\groupmidrule
Brazil\newline 1992 & Collor corruption scandal and impeachment & 0.65 & 0.35 & 0.30\newline [0.06, 0.57] & 0.36\newline [0.09, 0.64] & 0.92 & Yes & 0.25 \\*
Venezuela\newline 1993 & Carlos Andrés Pérez embezzlement case and removal & 0.38 & 0.11 & 0.27\newline [0.04, 0.52] & 0.29\newline [0.03, 0.55] & 0.96 & Yes & 0.25 \\*
Brazil\newline 2005 & Mensalão vote-buying scandal & 0.52 & 0.36 & 0.16\newline [$-$0.12, 0.48] & 0.22\newline [$-$0.07, 0.56] & 0.76 & Yes & 0.25 \\*
Brazil\newline 2014--2016 & Lava Jato (Petrobras) scandal & 0.81 & 0.32 & 0.50\newline [0.35, 0.60] & 0.40\newline [0.23, 0.52] & 0.98 & Yes & 0.58 \\*
Mexico\newline 2014--2015 & Casa Blanca scandal & 0.70 & 0.20 & 0.50\newline [0.25, 0.71] & 0.40\newline [0.15, 0.63] & 0.99 & Yes & 0.44 \\*
\groupmidrule
 & \textit{Hits (chance); local intervals above zero} &  &  &  & 4/5 &  & 5/5 & 1.77 \\*
\midrule
\multicolumn{9}{c}{\textit{Natural disaster}} \\*
\groupmidrule
Mexico\newline 1985 & Mexico City earthquake & 0.04 & 0.01 & 0.03\newline [$-$0.02, 0.10] & 0.03\newline [$-$0.02, 0.10] & 0.88 & Yes & 0.25 \\*
Costa Rica\newline 1991 & Limón earthquake & 0.00 & 0.01 & $-$0.01\newline [$-$0.08, 0.14] & 0.00\newline [$-$0.12, 0.15] & 0.46 & No & 0.25 \\*
Venezuela\newline 1999 & Vargas tragedy (floods and debris flows) & 0.00 & 0.01 & $-$0.01\newline [$-$0.03, 0.08] & $-$0.03\newline [$-$0.08, 0.06] & 0.43 & No & 0.25 \\*
Brazil\newline 2011 & Floods and landslides in the Rio de Janeiro mountain region & 0.00 & 0.02 & $-$0.02\newline [$-$0.04, 0.00] & $-$0.03\newline [$-$0.07, $-$0.00] & 0.21 & No & 0.25 \\*
Mexico\newline 2017 & Puebla earthquake & 0.02 & 0.01 & 0.01\newline [$-$0.03, 0.07] & 0.02\newline [$-$0.03, 0.08] & 0.67 & No & 0.25 \\*
\groupmidrule
 & \textit{Hits (chance); local intervals above zero} &  &  &  & 0/5 &  & 1/5 & 1.25 \\
\end{longtable}
\interlinepenalty=10000 \justify{\footnotesize {\itshape Note.} Episodes were listed with a verified source each (\hyperref[secA.5]{\textcolor{blue}{Appendix}~\ref*{secA.5}}). Episode share is the mean country-year share in the episode years; other years is the mean in the country's remaining years; the local difference compares the episode years with the three years before and after. Intervals come from 500 joint draws that resample the reference pages (the misclassification correction) and draw each country-year's share from its Jeffreys posterior given its pages (page draws only for natural disaster); they condition on the silver labels. Percentile is the mid-rank percentile of the episode's peak year within the country series, ranked on the unclipped corrected share (naïve for natural disaster); a hit is a percentile of at least 0.75 (rule 5); chance is the probability of a hit for an episode of that length, $1 - 0.75^{k}$, summed over the five episodes in the Hits row. The Vargas tragedy struck in mid-December 1999 and registers in the pages of 2000.}\par\medskip
}

The cross-item check supports the specificity of these two series (Appendix \hyperref[TABA9]{\textcolor{blue}{Table} \ref*{TABA9}}). On the 15 episodes of the other events, the economic crisis series reaches the top quartile four times and the scandal series three times, against about 4.3 and 4.6 hits expected by chance, while each scores five hits on its own episodes. The protest series reaches the top quartile in three of the five economic crises, against 2.1 expected by chance, which is weak evidence of overlap, in line with its correlation with the economic crisis series (0.17); the Brazilian protests and scandal of 1992 also share a country-year. The keyword series, in contrast, scores three hits on the economic crises and three on the scandals.

The protest series is weaker. Two protest episodes (the Caracazo in Venezuela in 1989 and the 2017 protests in Venezuela) reach the top quartile, against 1.25 expected by chance, and four are above their neighbouring years, but none of these differences has an interval that excludes zero. The Brazilian protests of 1992 and 2013 are above the country's average but not among its highest years, and the protests against the reform of the Instituto Costarricense de Electricidad (ICE) in Costa Rica in 2000 are missed entirely, with none of the seven frame pages of that year coded as reporting a protest. 

For natural disasters, only the 1985 Mexico City earthquake reaches the top quartile. The 2017 Puebla earthquake is coded on one of the 11 frame pages dated within three months of it, while the Limón earthquake of 1991 and the floods of 2011 in Rio de Janeiro are missed, with one and 14 pages in the same window. Two explanations of these misses, neither tested here, are possible. First, pages selected for resignation calls may rarely report a natural disaster, even when one occurs. Second, the deployed model may miss disasters that the pages do report, since its estimated sensitivity for this item is zero, although this estimate rests on a single silver positive.

The Vargas tragedy of 1999 also counts as a miss, but only because the check compares calendar years: the floods struck in mid-December 1999, only one Venezuelan frame page follows them in that year, and four of the seven pages of January and February 2000 are coded as reporting a recent disaster, which gives the country its highest share (0.15). These codes are consistent with the codebook, which counts an event as recent for about three months. Extending each disaster to the year its three-month window reaches would raise the hits to two, against 1.44 expected by chance, with a positive local difference in three of the five, so the item would still fail the check.

\subsection{Summary by Item}
\label{sec4.6}

\hyperref[TAB7]{\textcolor{blue}{Table} \ref*{TAB7}} applies the validation criteria to the series of the deployed model. No event item passes every check. Economic crises pass the stability, convergent and episode checks, but their agreement with the silver standard (F1 = 0.62) falls short of 0.7. Protests pass the stability and convergent checks, with weak discrimination from inflation in levels, but fail the silver-agreement check and are partial on episodes. Scandals pass the convergent and episode checks: their agreement with the silver standard (0.69) is just below the threshold, their stability is partial, and their convergent pass is marginal, does not survive longer bootstrap blocks and rests on a pairing that is partly circular. Natural disasters pass the convergent check against EM-DAT but fail the episode check, and neither the silver agreement nor the stability can be estimated. Only relevance passes both checks that apply to it.

These verdicts belong to Gemma 4: the two runner-up models, which are eligible and within the noise of the deployment margin, would not pass the stability check for economic crises, since Granite 4.2 would be partial ($\upkappa$ of 0.78 under P1 and 0.00 under P2) and Mistral Small 3.2 would fail (0.38 and $-$0.03; Appendix \hyperref[TABA6]{\textcolor{blue}{Table} \ref*{TABA6}}). The keyword baseline passes the convergent check for protests, economic crises and scandals but none of the episode checks, so the model series adds to a word list mainly in the documented episodes and in tracking recession years.

\begin{table}[!h] \centering \small \setlength{\tabcolsep}{3pt}
  \caption{Summary of the Label-Free Checks by Item}
  \label{TAB7}
\begin{tabular}{lccccccc}
\\[-1.8ex] \toprule \\[-1.8ex]
& & & & & \multicolumn{2}{c}{Keyword baseline} & \\ \cmidrule(lr){6-7}
Item & \shortstack{Silver\strut\\agreement} & \shortstack{Prompt\strut\\stability} & Convergent & \shortstack{Known\strut\\episodes} & Convergent & \shortstack{Known\strut\\episodes} & Corrected \\
\midrule
Relevance & pass & pass & n.a. & n.a. & n.a. & n.a. & n.a. \\
Protest & fail & pass & pass & partial & pass & fail & yes \\
Economic crisis & fail & pass & pass & pass & pass & partial & yes \\
Scandal & fail & partial & pass & pass & pass & partial & yes \\
Natural disaster & n.e. & n.e. & pass & fail & fail & fail & no \\
\bottomrule
\end{tabular}
\justify{\footnotesize {\itshape Note.} Checks of the series of the deployed model, Gemma 4 (31B). Criteria: silver agreement passes with F1 of at least 0.7; prompt stability passes with Cohen's $\upkappa$ of at least 0.7 under both P1 and P2 (partial under one); the convergent check passes when a matching measure has a positive pooled coefficient whose interval lies above zero and that exceeds every non-matching coefficient with the same transform, in levels or in changes (partial when it does not exceed them); the known-episodes check passes with at least twice the chance number of hits and a positive local difference in at least four of five episodes (partial with one of the two). The keyword baseline columns apply the convergent and episode criteria to the keyword series. n.e.: not estimable; n.a.: not applicable.}
\end{table}

\section{Discussion}
\label{sec5}

\looseness=-1 This paper focuses on how stochastic events in a historical press archive can be measured with local open-weight models and validated before human labels exist. The results show that the answer depends on the event. Economic crises pass every check that does not require human labels except agreement with the silver standard. Their codes are stable across prompt variants, they rise in every documented episode and in the episodes of other events no more often than chance, and they track recession years in levels and in changes and inflation in levels, while their F1-score of 0.62 falls short of the 0.7 criterion. Scandals rise in their documented episodes, track the resignation calls of the frame in a comparison that is partly circular and come close to the silver-agreement criterion (0.69), but their codes are less stable.

Protests pass the stability and convergent checks and are partial on episodes, with higher precision than recall against the silver standard. Natural disasters cannot be evaluated against the silver standard in this frame, which is consistent with the view that a measure should be evaluated on the population in which it will be used rather than on the task in general. They also register at most two of five documented disasters, although they track EM-DAT. These verdicts describe the series of the deployed model, and neither runner-up model, within the noise of the deployment margin, would pass the stability check for economic crises. A keyword baseline would pass the convergent check for three items but none of the episode checks, which is where the model series adds most to a word list.

The verdicts also depend on the thresholds, and stricter standards are defensible for measures that will enter substantive models. At 0.8, the level \cite{Krippendorff2019} sets for reliable data, only relevance would pass the silver-agreement check, and the stability check would pass for relevance, protests and economic crises, while scandals would fall from partial to fail. Requiring the lower bound of the interval rather than the point estimate to clear 0.7 is stricter still. Relevance would pass both checks (lower bounds of 0.85 for F1 and 0.77 for $\upkappa$), protests would be partial on the stability check (0.49 under P2) and scandals would fail it. Economic crises would keep their pass only because none of their positive codes changed under either variant, which gives degenerate intervals. In this sense, the criteria are better read as a scale of how much label-free evidence stands behind each measure than as a gate. Meeting the lower-bound standard would require more positive pages, through a larger reference sample or the keyword top-up of decision D6, while showing that the measures are accurate rather than consistent with the other models would require human-coded labels.

It is relevant to consider some potential limitations of this study. First, the silver standard measures agreement, not accuracy. If the six models share a bias (for example, a tendency to code background mentions as events, encouraged by a shared prompt), the consensus inherits it, and leave-one-out scoring cannot detect it. The reversed options of P2 offer a partial check, since a bias tied to the prompt's option order would show there. On the 60 variant pages, a majority of the five reference models codes four of the seven protest silver positives as events under both P0 and P2, four and then five of the seven scandal positives, and two of the three economic crisis positives under P0 but only one under P2. The economic crisis reference may, therefore, depend on the option order, although this check is a majority vote of hard codes on few pages. A human-coded reference sample would address this threat directly and allow the silver standard itself to be evaluated.

Second, the misclassification correction assumes that the error rates estimated on 240 pages hold across countries and decades. With 23 to 49 silver positives per corrected item, the correction is imprecise, as the width of its intervals shows; the convergent and episode checks bear on the ordering of country-years and cannot detect rates that differ by country, so a larger reference sample would be needed to estimate error rates by country.

The corrected levels also depend on the reference, by a factor of about two for protests, whose reference is the competence-weighted consensus only because one model (Nemotron 3 Nano, with a competence of 0.34) clears the threshold of rule 2. Against the plurality vote, the deployed model's protest recall is 0.70 rather than 0.40. Human labels on the reference sample, or protest levels reported as a range across the three references, would address this dependence. In addition, the same reference pages chose the deployed model and estimated its error rates, which makes its scores somewhat optimistic, and cross-fitting the choice and the error rates, or repeating the choice within the bootstrap, would remove this optimism. The choice of model may also not carry over to other prompts or pipeline settings, since these choices can interact \citep{McLaren2026}.

Third, the frame is selected on resignation-call coverage. The shares therefore describe how often events are reported on pages with a predicted call for a minister's resignation, not how often they occur. For the downstream models of ministerial turnover, this selection is a specific threat: an event is measured only when it is reported on a page with a predicted call for a minister's resignation, a precursor of the outcome, so the measurement error can differ between periods with and without exits, and country-years without any call drop out. It also makes the scandal pairing with resignation calls partly circular and may explain, together with the model's low sensitivity, the poor coverage of natural disasters. A frame drawn from all LAWR pages on each country, or at least a coded sample of pages outside the frame, would show how much event reporting lies outside it.

Fourth, LAWR selects stories by newsworthiness for an international readership, so events that matter domestically but not abroad may be under-reported, especially in smaller countries such as Costa Rica, whose median of 12 pages per year leaves single country-years uncertain. Comparing the Costa Rican and Venezuelan series with domestic press for a few years would show what LAWR leaves out, as the missed protests against the ICE reform in Costa Rica in 2000 suggest. Fifth, the models may know the documented episodes from their training data, which could raise their hits on the known-episodes check; comparing the hit rates of prominent and less-known episodes, or coding episode pages with names masked, would test this.

The list of documented episodes is also uneven, since three of the five scandals are Brazilian, none is Costa Rican and no protest is Mexican, and well-known cases such as the 2004 corruption cases against the former Costa Rican presidents Rafael Ángel Calderón and Miguel Ángel Rodríguez are absent. A list drawn from a named reference work, compiled without access to the series, would address this. Finally, the measures are validated as country-year shares, while the minister-month panels for which they are intended require a finer resolution, which would need monthly aggregates checked against dated episodes; the Vargas tragedy, which registers in the year after it struck, shows what annual shares can miss.

In this context, the next steps follow from these limitations. Before the measures enter survival models of ministerial turnover, the reference sample should be coded by humans in order to estimate the silver standard's own error, and the natural disaster item should be either redefined on a frame that is not selected on resignation calls or replaced with EM-DAT. The shares could also be compared with data on presidential cabinets \citep{Camerlo2020}. A potential avenue for protests is the keyword top-up defined in the codebook, which would add pages with protest vocabulary to the reference sample as a separate stratum with its own weights, so that the design-weighted estimates remain valid while the number of positive cases on which recall is estimated grows.

Despite these limitations, this work constitutes a contribution to the measurement of political events with language models. It shows that a panel of local open-weight models, a codebook checked on a development sample and explicit analysis rules can produce country-year measures whose validity can be assessed, item by item, without human labels, and that the same assessment ranks the measures by the evidence behind them, with the deployed model's economic crisis series strongest and every measure still in need of human coding before it is used in substantive models. In summary, this working paper offers a documented design for the stage of a project in which gold-standard data are not yet available.

\bibliographystyle{apalike}
\bibliography{refs/references}
\pagebreak

\section*{Additional Information}
\label{Additional Information}
\addcontentsline{toc}{section}{Additional Information}

\subsection*{Declaration of Conflicting Interests}
\addcontentsline{toc}{subsection}{Declaration of Conflicting Interests}

The author declares no potential conflicts of interest with respect to the research, authorship and/or publication of this article.

\subsection*{Funding}
\addcontentsline{toc}{subsection}{Funding}

This work was supported by the Fondo de Inserción o Enlace UDP 2025 of the Vicerrectoría de Investigación e Innovación, Universidad Diego Portales (Resolución Nº 227/2024). Access to the LAWR archive was funded by St Hilda's College, University of Oxford (Muriel Wise Fund), and the Society for Latin American Studies (Postgraduate and Postdoctoral Award), as acknowledged in \cite{GonzalezBustamante2026SSCR}.

\subsection*{Data Availability Statement}
\addcontentsline{toc}{subsection}{Data Availability Statement}

The code, the codebook, the prompts and their hashes, the sample keys, the frame page identifiers, the page-level model codes, the country-year shares, the resignation-call measures, the episode list and the validation tables are available from the author on request. The consensus was estimated with version 0.1.0 (beta release) of the CWCD package \citep{OCPSG2026CWCD}. The LAWR text is under copyright and is not distributed; page identifiers allow the frame to be rebuilt by researchers with access to the archive. EM-DAT is distributed under a non-commercial licence, so only statistics derived from it are reported.

\pagebreak

\section*{Appendix}
\addcontentsline{toc}{section}{Appendix}
\label{Appendix}
\setcounter{equation}{0}
\setcounter{table}{0}
\setcounter{figure}{0}
\setcounter{subsection}{0}
\renewcommand{\thetable}{A.\arabic{table}}
\renewcommand{\thefigure}{A.\arabic{figure}}
\renewcommand{\thesubsection}{A.\arabic{subsection}}
\renewcommand{\theHequation}{A.\arabic{equation}}
\renewcommand{\theHtable}{A.\arabic{table}}
\renewcommand{\theHfigure}{A.\arabic{figure}}
\renewcommand{\theHsubsection}{A.\arabic{subsection}}

\addtocontents{toc}{\protect\setcounter{tocdepth}{3}}
\makeatletter
\def\ext@table{toc}
\def\toclevel@table{3}
\@starttoc{toc}
\makeatother

\clearpage
\subsection{Prompts}
\label{secA.1}

The canonical system prompt (P0) is reproduced below. Each call adds a user turn with the target country, the issue date, the page text and one of the five questions, followed by the instruction “Answer with the letter of the option that fits best.” The paraphrased version (P1) is available from the author, and the hashes of all 15 prompts are listed in \hyperref[TABA1]{\textcolor{blue}{Table} \ref*{TABA1}}.

\begin{quote}\footnotesize
You are a careful research assistant. You code pages of the Latin American Weekly Report, a newsletter on Latin American politics and economics, for a study of crises in presidential democracies. Each page comes from one weekly issue and may hold several stories. The OCR text can contain errors and fragments of neighbouring columns. You are told the target country and the issue date. Code only what the page reports about the target country, using only the definitions below and the page itself, not outside knowledge. “Recent” means within about three months before the issue date, or still ongoing.

RELEVANCE. A page is domestic when at least one story is mainly about the target country's domestic politics, economy or society. It is external when the target country appears only in stories about its foreign relations or about other countries or regional affairs. It is none when the target country is absent or named only in passing.

PROTEST. A protest is collective action by civilians outside institutional channels: demonstrations, marches, general or sectoral strikes, riots, looting, roadblocks, and occupations of land or buildings. Armed insurgency, guerrilla activity, terrorism, coups, military rebellions, election campaigning, parliamentary or party opposition, lobbying and lawsuits are not protests.

ECONOMIC CRISIS. An economic crisis is acute economic distress reported as a crisis or shock: a currency crisis or sharp devaluation, hyperinflation or an inflation surge, a debt crisis (default, moratorium or rescheduling under pressure), a banking or financial crisis, a sharp recession or collapse in output, an emergency stabilisation or IMF programme, a collapse in export prices that hits the economy, or severe shortages. Routine economic news, budgets, ordinary policy decisions, figures without crisis framing and long-run structural problems are not economic crises.

SCANDAL. A scandal is a public allegation or revelation of wrongdoing (corruption, bribery, embezzlement, influence peddling, illegal party financing, abuse of power, illegal surveillance, human-rights abuses or personal misconduct) involving the president, ministers, senior officials, state agencies, or the governing party or coalition (including its legislators). Allegations of government negligence or wrongdoing over a technological accident (an explosion, spill or dam failure) also count as a scandal. Criticism of policy or performance without alleged wrongdoing, cases involving only the opposition or private individuals, and general statements about corruption are not scandals.

NATURAL DISASTER. A natural disaster is a natural hazard that affects the target country: an earthquake, volcanic eruption, landslide, flood, storm or hurricane, drought, extreme heat or cold, or wildfire. Technological accidents (explosions, spills, dam failures, industrial accidents) and epidemics are not natural disasters; a technological accident counts only as a scandal, when government negligence or wrongdoing is alleged.
\end{quote}

The five question blocks of P0 read:

\begin{quote}\footnotesize
Question: How relevant is this page to the target country, as defined above?\\
A = None: the target country is absent or named only in passing.\\
B = External: the target country appears only in stories about its foreign relations or about other countries or regional affairs.\\
C = Domestic: at least one story is mainly about the target country’s domestic politics, economy or society.\\
Answer with the letter of the option that fits best.

Question: What does the page report about protest in the target country, as defined above?\\
A = No protest in the target country is referred to.\\
B = Mention only: protest is referred to as background, as a past event, or as a threat, call or plan that has not happened yet.\\
C = A protest under way or recent in the target country is reported.\\
Answer with the letter of the option that fits best.

Question: What does the page report about an economic crisis in the target country, as defined above?\\
A = No economic crisis in the target country is referred to.\\
B = Mention only: an economic crisis is referred to as background, as a past episode, or as a warning or forecast.\\
C = An acute economic crisis under way or recent in the target country is reported.\\
Answer with the letter of the option that fits best.

Question: What does the page report about a scandal in the target country, as defined above?\\
A = No scandal in the target country is referred to.\\
B = Mention only: an old scandal is referred to as background, or corruption is discussed in general.\\
C = New allegations or new developments of a scandal in the target country are reported as current.\\
Answer with the letter of the option that fits best.

Question: What does the page report about a natural disaster in the target country, as defined above?\\
A = No natural disaster in the target country is referred to.\\
B = Mention only: a past disaster is referred to as background, or a risk or warning is reported.\\
C = A natural disaster that struck recently, or its ongoing effects, relief or reconstruction, is reported.\\
Answer with the letter of the option that fits best.
\end{quote}

\begin{table}[H] \setstretch{1} \centering \footnotesize
  \caption{Prompt Hashes}
  \label{TABA1}
\begin{tabular}{lll}
\\[-1.8ex] \toprule \\[-1.8ex]
Variant & Item & SHA-256 (first 16 characters) \\
\midrule
P0 & Relevance & \texttt{27f39e6dc301d549} \\
P0 & Protest & \texttt{4bf05b2230cef0ce} \\
P0 & Economic crisis & \texttt{c9ab6940f7754d20} \\
P0 & Scandal & \texttt{3eb7257d87639260} \\
P0 & Natural disaster & \texttt{db452d2faf72e422} \\
P1 & Relevance & \texttt{8f1c55e70bc8e013} \\
P1 & Protest & \texttt{256b51e7808146e7} \\
P1 & Economic crisis & \texttt{0a822bf62e20e55a} \\
P1 & Scandal & \texttt{9e0083c04e851c8f} \\
P1 & Natural disaster & \texttt{d5d73421fa5ad698} \\
P2 & Relevance & \texttt{b1c43166646c3f14} \\
P2 & Protest & \texttt{41c063065b67a3e3} \\
P2 & Economic crisis & \texttt{9a5e567275cddc87} \\
P2 & Scandal & \texttt{4ad68bafd37ce8fa} \\
P2 & Natural disaster & \texttt{17f57984702b348d} \\
\bottomrule
\end{tabular}
\justify{\footnotesize {\itshape Note.} SHA-256 hash of the system prompt and the question block of each prompt. These prompts were used in all runs.}
\end{table}

\clearpage
\subsection{Model Comparison, Settings and Computation}
\label{secA.2}

\hyperref[TABA2]{\textcolor{blue}{Table} \ref*{TABA2}} reports the F1-score and recall of every model and the inputs of the deployment rule, \hyperref[TABA5]{\textcolor{blue}{Table} \ref*{TABA5}} the inference settings and \hyperref[TABA6]{\textcolor{blue}{Table} \ref*{TABA6}} prompt stability by item. \hyperref[TABA3]{\textcolor{blue}{Table} \ref*{TABA3}} reports the time and energy of each run. Energy was measured with CodeCarbon \citep{CodeCarbon2026} and, as a check, by sampling the GPU's power draw with \texttt{nvidia-smi}; the deployed model did not fit in the GPU's memory and ran partly on the processor, which explains its longer time per call \citep[see also][]{Lannelongue2021, Luccioni2023}.

\begin{table}[H] \setstretch{1} \centering \footnotesize \setlength{\tabcolsep}{3.5pt}
  \caption{Silver-Standard Agreement by Model and the Deployment Rule}
  \label{TABA2}
\begin{tabular}{llllll}
\\[-1.8ex] \toprule \\[-1.8ex]
Model & R F1 & \multicolumn{1}{p{2.2cm}}{\centering P F1 (recall)} & \multicolumn{1}{p{2.2cm}}{\centering E F1 (recall)} & \multicolumn{1}{p{2.2cm}}{\centering S F1 (recall)} & \multicolumn{1}{p{2.2cm}}{\centering Mean F1 (P, E, S, D) [95\% CI]} \\
\midrule
Gemma 4 (31B) & 0.89 & 0.50 (0.40) & 0.62 (0.69) & 0.69 (0.65) & 0.455 [0.376, 0.521] \\
Granite 4.2 (8B) & 0.79 & 0.52 (0.49) & 0.68 (0.89) & 0.56 (0.46) & 0.442 [0.365, 0.505] \\
Mistral Small 3.2 (24B) & 0.88 & 0.47 (0.36) & 0.58 (0.47) & 0.70 (0.69) & 0.440 [0.366, 0.505] \\
GPT-OSS (20B) & 0.88 & 0.54 (0.46) & 0.38 (0.24) & 0.69 (0.59) & 0.404 [0.328, 0.471] \\
Nemotron 3 Nano (30B) & 0.76 & 0.49 (0.48) & 0.47 (0.73) & 0.46 (0.80) & 0.353 [0.283, 0.420] \\
Qwen3.6 (35B) & 0.89 & 0.36 (0.22) & 0.44 (0.28) & 0.59 (0.41) & 0.346 [0.258, 0.419] \\
\midrule
\addlinespace
Model & P2 binary & Invalid & Eligible & Chosen & \multicolumn{1}{p{2.2cm}}{\centering Gap to chosen [95\% CI]} \\
\midrule
Gemma 4 (31B) & 0.980 & 0.00\% & Yes & Yes & -- \\
Granite 4.2 (8B) & 0.933 & 0.00\% & Yes & No & 0.012 [$-$0.049, 0.071] \\
Mistral Small 3.2 (24B) & 0.970 & 0.00\% & Yes & No & 0.014 [$-$0.056, 0.077] \\
GPT-OSS (20B) & 0.977 & 1.05\% & No & No & 0.051 [$-$0.013, 0.112] \\
Nemotron 3 Nano (30B) & 0.927 & 0.00\% & Yes & No & 0.101 [0.025, 0.175] \\
Qwen3.6 (35B) & 0.920 & 0.00\% & Yes & No & 0.108 [0.051, 0.175] \\
\bottomrule
\end{tabular}
\justify{\footnotesize {\itshape Note.} F1 and recall against the leave-one-out silver standard on the 240 reference pages (design-weighted). The natural disaster F1 is not estimable (one silver positive; \hyperref[TAB4]{\textcolor{blue}{Table} \ref*{TAB4}}) and enters the mean as zero for every model, which leaves the ranking unchanged. The deployment rule chooses the highest mean F1 over P, E, S and D among models with invalid output under 1\% and P2 binary agreement of at least 0.9; ties go to the faster model, and none occurred. The gap is the chosen model's mean F1 minus the model's, with an interval from 1,000 paired stratified bootstrap draws of the reference pages.}
\end{table}

\begin{table}[H] \setstretch{1} \centering \footnotesize
  \caption{Model Panel and Inference Settings}
  \label{TABA5}
\begin{tabular}{l>{\raggedright\arraybackslash}p{2.3cm}l>{\raggedright\arraybackslash}p{2.7cm}>{\raggedright\arraybackslash}p{3.9cm}}
\\[-1.8ex] \toprule \\[-1.8ex]
Model & Developer & Parameters & Quantisation & Ollama tag and digest \\
\midrule
Granite 4.2 (8B) & IBM & 8.8B & Q4\_K\_M & \texttt{granite4.2:8b}\newline \texttt{f586c02fdecd} \\
GPT-OSS (20B) & OpenAI & 20.9B & MXFP4 & \texttt{gpt-oss:20b}\newline \texttt{f38aa0c53da5} \\
Mistral Small 3.2 (24B) & Mistral AI & 24.0B & Q4\_K\_M & \texttt{mistral-small3.2:24b}\newline \texttt{5a408ab55df5} \\
Qwen3.6 (35B) & Alibaba & 35.5B & Q4\_K\_M & \texttt{qwen3.6:35b}\newline \texttt{096fdbd02fe6} \\
Nemotron 3 Nano (30B) & NVIDIA & 31.6B & Q4\_K\_M & \texttt{nemotron-3-nano:30b}\newline \texttt{7487f38ecf24} \\
Gemma 4 (31B) & Google & 31.3B & Q4\_K\_M & \texttt{gemma4:31b}\newline \texttt{6316f0629137} \\
\midrule
\addlinespace
Model & Thinking & Output cap & Answer & Probabilities \\
\midrule
Granite 4.2 (8B) & off & 16 & JSON schema (letter enum) & answer-token log-probabilities \\
GPT-OSS (20B) & low (cannot be disabled) & 1,024 & JSON schema (letter enum) & answer-token log-probabilities \\
Mistral Small 3.2 (24B) & no switch & 16 & JSON schema (letter enum) & answer-token log-probabilities \\
Qwen3.6 (35B) & off & 4 & prefilled assistant turn & one-hot in the consensus \\
Nemotron 3 Nano (30B) & off & 16 & JSON schema (letter enum) & answer-token log-probabilities \\
Gemma 4 (31B) & off & 16 & JSON schema (letter enum) & answer-token log-probabilities \\
\bottomrule
\end{tabular}
\justify{\footnotesize {\itshape Note.} All models were served by Ollama 0.40.7 at temperature 0, with a fixed seed and a context of 8,192 tokens; pages above 3,000 words would have been cut from the end (none was). Below each Ollama tag, the digest gives the first 12 characters of the SHA-256 of the weights, checked at the start and end of every run. With a JSON schema, the answer is constrained to the option letters; the option probabilities come from the log-probabilities of the answer token, and the letter maps to the level through the variant's option order (reversed in P2). GPT-OSS (20B) cannot disable reasoning, so its cap leaves room for it.}
\end{table}

\begin{table}[H] \setstretch{1} \centering \footnotesize \setlength{\tabcolsep}{4pt}
  \caption{Prompt Stability by Item: Cohen's Kappa against the Canonical Prompt}
  \label{TABA6}
\begin{tabular}{lllll}
\\[-1.8ex] \toprule \\[-1.8ex]
Model & P1: R & P1: P & P1: E & P1: S \\
\midrule
Gemma 4 (31B) & 0.93 [0.83, 1.00] & 1.00 [1.00, 1.00] & 1.00 [1.00, 1.00] & 0.47 [$-$0.04, 0.88] \\
Granite 4.2 (8B) & 0.61 [0.35, 0.83] & 0.86 [0.58, 1.00] & 0.78 [0.31, 1.00] & 0.55 [0.00, 1.00] \\
Mistral Small 3.2 (24B) & 0.57 [0.39, 0.76] & 0.65 [$-$0.02, 1.00] & 0.38 [0.00, 1.00] & 0.84 [0.51, 1.00] \\
GPT-OSS (20B) & 0.79 [0.63, 0.93] & 0.63 [0.21, 0.91] & 0.00 [0.00, 0.00] & 0.64 [$-$0.02, 1.00] \\
Nemotron 3 Nano (30B) & 0.66 [0.30, 0.90] & 0.41 [0.00, 0.78] & 0.71 [0.42, 0.92] & 0.57 [0.39, 0.75] \\
Qwen3.6 (35B) & 0.79 [0.62, 0.93] & -- & 0.66 [0.00, 1.00] & $-$0.02 [$-$0.05, 0.00] \\
\midrule
\addlinespace
Model & P2: R & P2: P & P2: E & P2: S \\
\midrule
Gemma 4 (31B) & 0.90 [0.77, 1.00] & 0.88 [0.49, 1.00] & 1.00 [1.00, 1.00] & 0.73 [0.00, 1.00] \\
Granite 4.2 (8B) & 0.58 [0.31, 0.79] & 0.70 [0.26, 1.00] & 0.00 [0.00, 0.00] & 0.00 [0.00, 0.00] \\
Mistral Small 3.2 (24B) & 0.90 [0.77, 1.00] & 0.85 [0.00, 1.00] & $-$0.03 [$-$0.06, 0.00] & 0.91 [0.66, 1.00] \\
GPT-OSS (20B) & 0.93 [0.83, 1.00] & 0.91 [0.66, 1.00] & 0.66 [0.00, 1.00] & 0.78 [0.37, 1.00] \\
Nemotron 3 Nano (30B) & 0.71 [0.44, 0.94] & 0.84 [0.57, 1.00] & 0.37 [$-$0.03, 0.64] & 0.75 [0.57, 0.90] \\
Qwen3.6 (35B) & 0.70 [0.50, 0.87] & 0.00 [0.00, 0.00] & 0.41 [0.00, 0.78] & 0.16 [0.00, 0.46] \\
\bottomrule
\end{tabular}
\justify{\footnotesize {\itshape Note.} Cohen's $\upkappa$ for the binary code (top level against the rest) between P0 and the paraphrase (P1) or the reversed options (P2), on 60 reference pages per comparison, with 95\% intervals from 1,000 bootstrap draws of the pages within country. Kappa is undefined when neither run codes a positive (natural disaster, omitted). The deployed model codes 5 protest, 7 economic crisis and 5 scandal positives among these 60 pages under P0, so single pages move the coefficients. Repeated runs with P0 give $\upkappa$ = 1 for the deployed model on every item with positives.}
\end{table}

\begin{table}[H] \setstretch{1} \centering \footnotesize
  \caption{Computation and Energy by Run}
  \label{TABA3}
\begin{tabular}{llrrrr}
\\[-1.8ex] \toprule \\[-1.8ex]
Set & Model & Calls & Hours & Energy (kWh) & CO$_2$e (kg) \\
\midrule
Dev (40 pages) & Gemma 4 (31B) & 200 & 0.3 & 0.064 & 0.017 \\
Dev (40 pages) & Granite 4.2 (8B) & 200 & 0.1 & 0.018 & 0.005 \\
Dev (40 pages) & Mistral Small 3.2 (24B) & 200 & 0.2 & 0.038 & 0.010 \\
Dev (40 pages) & GPT-OSS (20B) & 200 & 0.2 & 0.041 & 0.011 \\
Dev (40 pages) & Nemotron 3 Nano (30B) & 200 & 0.3 & 0.036 & 0.010 \\
Dev (40 pages) & Qwen3.6 (35B) & 200 & 0.2 & 0.027 & 0.007 \\
Reference (240 pages) & Gemma 4 (31B) & 2,200 & 3.6 & 0.679 & 0.182 \\
Reference (240 pages) & Granite 4.2 (8B) & 2,200 & 1.5 & 0.146 & 0.039 \\
Reference (240 pages) & Mistral Small 3.2 (24B) & 2,200 & 2.3 & 0.396 & 0.106 \\
Reference (240 pages) & GPT-OSS (20B) & 2,200 & 2.4 & 0.408 & 0.109 \\
Reference (240 pages) & Nemotron 3 Nano (30B) & 2,200 & 2.8 & 0.315 & 0.084 \\
Reference (240 pages) & Qwen3.6 (35B) & 2,200 & 2.3 & 0.267 & 0.071 \\
Full frame (4,823 pages) & Gemma 4 (31B) & 24,115 & 38.9 & 7.582 & 2.029 \\
\bottomrule
\end{tabular}
\justify{\footnotesize {\itshape Note.} Wall-clock hours of the run sessions and energy measured by CodeCarbon \citep{CodeCarbon2026} in machine mode (CPU, GPU and RAM) on one workstation, with emissions at the Netherlands grid intensity. The full-frame run was split into six sessions.}
\end{table}

\clearpage
\subsection{Additional Validation Results}
\label{secA.3}

\hyperref[TABA7]{\textcolor{blue}{Table} \ref*{TABA7}} reports the consensus competences and the relevance gate, \hyperref[TABA8]{\textcolor{blue}{Table} \ref*{TABA8}} the sensitivity of the correction to the reference, \hyperref[TABA9]{\textcolor{blue}{Table} \ref*{TABA9}} the discriminant checks, \hyperref[TABA10]{\textcolor{blue}{Table} \ref*{TABA10}} the within-country correlations behind \hyperref[TAB5]{\textcolor{blue}{Table} \ref*{TAB5}} and \hyperref[TABA12]{\textcolor{blue}{Table} \ref*{TABA12}} the sensitivity of the convergent correlations to the bootstrap and to each country.

\begin{table}[H] \setstretch{1} \centering \footnotesize \setlength{\tabcolsep}{4pt}
  \caption{Consensus Competences and the Relevance Gate}
  \label{TABA7}
\begin{tabular}{lrrrrrll}
\\[-1.8ex] \toprule \\[-1.8ex]
Model & R & P & E & S & D & \multicolumn{1}{p{2.3cm}}{\centering Gate sensitivity [95\% CI]} & \multicolumn{1}{p{2.3cm}}{\centering Gate specificity [95\% CI]} \\
\midrule
Gemma 4 (31B) & 0.839 & 0.167 & 0.553 & 0.857 & 0.016 & 0.85 [0.79, 0.90] & 0.92 [0.85, 0.98] \\
Granite 4.2 (8B) & 0.035 & 0.113 & 0.454 & 0.304 & 0.001 & 1.00 [1.00, 1.00] & 0.01 [0.00, 0.02] \\
Mistral Small 3.2 (24B) & 0.981 & 0.062 & 0.796 & 0.927 & 0.001 & 0.95 [0.92, 0.99] & 0.47 [0.35, 0.58] \\
GPT-OSS (20B) & 0.659 & 0.196 & 0.418 & 0.743 & 0.016 & 0.93 [0.89, 0.97] & 0.65 [0.53, 0.79] \\
Nemotron 3 Nano (30B) & 0.008 & 0.342 & 0.891 & 0.721 & 0.001 & 0.99 [0.98, 1.00] & 0.02 [0.00, 0.07] \\
Qwen3.6 (35B) & 0.795 & 0.066 & 0.447 & 0.443 & 0.002 & 0.94 [0.90, 0.97] & 0.62 [0.48, 0.76] \\
\bottomrule
\end{tabular}
\justify{\footnotesize {\itshape Note.} Competences are the CWCD estimates for each model on the full panel of six; rule 2 replaces CWCD by the plurality vote for an item on which all are below 0.2 (natural disaster). The gate columns score each model's relevance code as rule 1 uses it (not “none”) against the leave-one-out silver standard's relevance code, design-weighted, with intervals from 1,000 stratified bootstrap draws.}
\end{table}

\begin{table}[H] \setstretch{1} \centering \footnotesize
  \caption{Sensitivity of the Correction to the Silver Reference}
  \label{TABA8}
\begin{tabular}{>{\raggedright\arraybackslash}p{1.5cm}>{\raggedright\arraybackslash}p{2.4cm}rrrrrr}
\\[-1.8ex] \toprule \\[-1.8ex]
Item & Reference & \multicolumn{1}{p{1.5cm}}{\centering Silver positives} & Se & FPR & Se $-$ FPR & \multicolumn{1}{p{1.5cm}}{\centering Mean corrected share} & \multicolumn{1}{p{1.5cm}}{\centering Rank correlation} \\
\midrule
Protest & primary (leave-one-out) & 25 & 0.40 & 0.02 & 0.38 & 0.126 & 1.00 \\
 & all-six CWCD & 29 & 0.53 & 0.00 & 0.53 & 0.120 & 1.00 \\
 & plurality (leave-one-out) & 11 & 0.70 & 0.03 & 0.67 & 0.063 & 0.99 \\
Economic crisis & primary (leave-one-out) & 23 & 0.69 & 0.06 & 0.63 & 0.086 & 1.00 \\
 & all-six CWCD & 25 & 0.83 & 0.03 & 0.80 & 0.083 & 0.95 \\
 & plurality (leave-one-out) & 19 & 0.76 & 0.07 & 0.70 & 0.073 & 1.00 \\
Scandal & primary (leave-one-out) & 49 & 0.65 & 0.07 & 0.59 & 0.188 & 1.00 \\
 & all-six CWCD & 38 & 0.88 & 0.05 & 0.84 & 0.149 & 0.99 \\
 & plurality (leave-one-out) & 30 & 0.93 & 0.07 & 0.86 & 0.129 & 1.00 \\
\bottomrule
\end{tabular}
\justify{\footnotesize {\itshape Note.} The correction of \hyperref[EQ1]{\textcolor{blue}{Equation} \ref*{EQ1}} re-estimated against three references: the primary leave-one-out reference (rule 2), the CWCD consensus of all six models (which includes the deployed model) and the leave-one-out plurality vote. Mean corrected share is the mean over the 147 country-years; rank correlation is the Spearman correlation of the country-year series with the primary one, which differs from 1 only through clipping at zero (and, for one scandal country-year, at one).}
\end{table}

\begin{table}[H] \setstretch{1} \centering \footnotesize \setlength{\tabcolsep}{3pt}
  \caption{Discriminant Checks: Cross-Item Episode Hits and Correlations among the Series}
  \label{TABA9}
\begin{tabular}{llllll}
\\[-1.8ex] \toprule \\[-1.8ex]
Episodes (rows) & Chance & P series & E series & S series & D series \\
\midrule
Protest & 1.25 & 2/5 (1) & 1/5 (2) & 2/5 (3) & 1/5 (2) \\
Economic crisis & 2.14 & 3/5 (4) & 5/5 (3) & 1/5 (1) & 2/5 (3) \\
Scandal & 1.77 & 2/5 (1) & 1/5 (0) & 5/5 (3) & 2/5 (0) \\
Natural disaster & 1.25 & 0/5 (0) & 2/5 (3) & 0/5 (1) & 1/5 (1) \\
\midrule
\addlinespace
Series (rows) & $\uprho$ with P & $\uprho$ with E & $\uprho$ with S & $\uprho$ with D &  \\
\midrule
Protest & -- & 0.17 [$-$0.02, 0.31] & 0.15 [$-$0.03, 0.34] & 0.00 [$-$0.16, 0.14] &  \\
Economic crisis & 0.17 [$-$0.02, 0.31] & -- & $-$0.05 [$-$0.25, 0.14] & 0.05 [$-$0.11, 0.22] &  \\
Scandal & 0.15 [$-$0.03, 0.34] & $-$0.05 [$-$0.25, 0.14] & -- & $-$0.01 [$-$0.16, 0.18] &  \\
Natural disaster & 0.00 [$-$0.16, 0.14] & 0.05 [$-$0.11, 0.22] & $-$0.01 [$-$0.16, 0.18] & -- &  \\
\bottomrule
\end{tabular}
\justify{\footnotesize {\itshape Note.} Hits: the number of a row's five episodes on which each item's series reaches the top quartile of its country series (rule 5), with the keyword series' hits in parentheses; the diagonal repeats \hyperref[TAB6]{\textcolor{blue}{Table} \ref*{TAB6}}. Chance is the number of hits expected by chance for the row's episodes, $\sum (1 - 0.75^{k})$, which applies to every series. Correlations: pooled Spearman coefficients between the row item's series and the column item's series in levels (weighted by the number of years minus three), with moving-block bootstrap intervals.}
\end{table}

\begin{table}[H] \setstretch{1} \centering \footnotesize
  \caption{Within-Country Spearman Correlations with the Matching Measures (Levels)}
  \label{TABA10}
\begin{tabular}{l>{\raggedright\arraybackslash}p{4.2cm}llll}
\\[-1.8ex] \toprule \\[-1.8ex]
Item & External measure & Brazil & Venezuela & Costa Rica & Mexico \\
\midrule
Protest & GDELT protest events (CAMEO 14) & $-$0.17 (33) & 0.21 (38) & $-$0.05 (38) & 0.04 (38) \\
 & GDELT protest share of negative events & 0.08 (33) & 0.47 (38) & $-$0.02 (38) & 0.43 (38) \\
 & GDELT negative events against the government & $-$0.18 (33) & 0.20 (38) & $-$0.04 (38) & $-$0.01 (38) \\
\midrule
Economic crisis & Recession (WDI) & 0.44 (33) & 0.42 (38) & 0.32 (38) & 0.44 (38) \\
 & Log(1 + inflation) (WDI) & 0.64 (33) & 0.88 (8) & 0.51 (38) & 0.60 (38) \\
 & GDELT negative events against the government & $-$0.54 (33) & $-$0.14 (38) & $-$0.41 (38) & $-$0.35 (38) \\
\midrule
Scandal & Minister-months under a resignation call & 0.11 (33) & 0.38 (38) & 0.22 (38) & 0.12 (38) \\
 & New resignation calls & $-$0.06 (33) & 0.38 (38) & 0.23 (38) & $-$0.03 (38) \\
\midrule
Natural disaster & EM-DAT natural disasters & 0.41 (33) & 0.03 (38) & 0.23 (38) & 0.22 (38) \\
 & EM-DAT major natural disasters & $-$0.01 (33) & $-$0.09 (38) & 0.29 (38) & 0.46 (38) \\
 & Log(1 + EM-DAT deaths) & 0.09 (33) & 0.07 (38) & 0.25 (38) & 0.57 (38) \\
\bottomrule
\end{tabular}
\justify{\footnotesize {\itshape Note.} Coefficients for the corrected series (naïve for natural disaster), with the number of years in parentheses. The pooled coefficients in \hyperref[TAB5]{\textcolor{blue}{Table} \ref*{TAB5}} are the means of their Fisher-$z$ transforms, weighted by the number of years minus three.}
\end{table}

{\footnotesize\setstretch{1} \setlength{\tabcolsep}{4pt}\setlength{\LTcapwidth}{\textwidth}\setlength{\LTleft}{0pt}\setlength{\LTright}{0pt}
\begin{longtable}{@{\extracolsep{\fill}}>{\raggedright\arraybackslash}p{4.2cm}lrll>{\raggedright\arraybackslash}p{3.1cm}}
\caption{Sensitivity of the Convergent Correlations}\label{TABA12} \\
\toprule
External measure & Transform & $\uprho$ & \shortstack[l]{95\% CI\\(blocks of 3)} & \shortstack[l]{95\% CI\\(blocks of 5)} & \shortstack[l]{Leaving one\\country out} \\
\midrule
\endfirsthead
\multicolumn{6}{r}{(continued)} \\
\toprule
External measure & Transform & $\uprho$ & \shortstack[l]{95\% CI\\(blocks of 3)} & \shortstack[l]{95\% CI\\(blocks of 5)} & \shortstack[l]{Leaving one\\country out} \\
\midrule
\endhead
\endfoot
\bottomrule
\endlastfoot
\multicolumn{6}{c}{\textit{Protest}} \\*
\groupmidrule
GDELT protest events (CAMEO 14) & Level & 0.01 & [$-$0.17, 0.23] & [$-$0.17, 0.22] & $-$0.06 (Venezuela)\newline 0.07 (Brazil) \\*
GDELT protest events (CAMEO 14) & Change & 0.35 & [0.21, 0.48] & [0.21, 0.45] & 0.23 (Venezuela)\newline 0.48 (Costa Rica) \\*
GDELT protest share of negative events & Level & 0.26 & [0.11, 0.40] & [0.11, 0.40] & 0.18 (Venezuela)\newline 0.35 (Costa Rica) \\*
GDELT protest share of negative events & Change & 0.30 & [0.14, 0.44] & [0.17, 0.43] & 0.16 (Venezuela)\newline 0.40 (Costa Rica) \\*
GDELT negative events against the government & Level & 0.00 & [$-$0.18, 0.25] & [$-$0.18, 0.24] & $-$0.07 (Venezuela)\newline 0.05 (Brazil) \\*
GDELT negative events against the government & Change & 0.17 & [0.00, 0.31] & [0.03, 0.33] & 0.09 (Venezuela)\newline 0.27 (Costa Rica) \\*
\midrule
\multicolumn{6}{c}{\textit{Economic crisis}} \\*
\groupmidrule
Recession (WDI) & Level & 0.41 & [0.29, 0.55] & [0.29, 0.53] & 0.39 (Mexico)\newline 0.44 (Costa Rica) \\*
Recession (WDI) & Change & 0.31 & [0.12, 0.51] & [0.16, 0.52] & 0.24 (Mexico)\newline 0.37 (Costa Rica) \\*
Log(1 + inflation) (WDI) & Level & 0.61 & [0.36, 0.71] & [0.39, 0.70] & 0.59 (Venezuela)\newline 0.65 (Costa Rica) \\*
Log(1 + inflation) (WDI) & Change & 0.06 & [$-$0.18, 0.20] & [$-$0.14, 0.17] & 0.01 (Mexico)\newline 0.14 (Costa Rica) \\*
GDELT negative events against the government & Level & $-$0.36 & [$-$0.57, $-$0.16] & [$-$0.58, $-$0.09] & $-$0.43 (Venezuela)\newline $-$0.30 (Brazil) \\*
GDELT negative events against the government & Change & $-$0.06 & [$-$0.23, 0.11] & [$-$0.19, 0.12] & $-$0.10 (Brazil)\newline $-$0.01 (Costa Rica) \\*
\midrule
\multicolumn{6}{c}{\textit{Scandal}} \\*
\groupmidrule
Minister-months under a resignation call & Level & 0.21 & [0.01, 0.34] & [$-$0.02, 0.27] & 0.15 (Venezuela)\newline 0.25 (Mexico) \\*
Minister-months under a resignation call & Change & 0.06 & [$-$0.13, 0.19] & [$-$0.14, 0.17] & $-$0.02 (Costa Rica)\newline 0.12 (Brazil) \\*
New resignation calls & Level & 0.14 & [$-$0.02, 0.30] & [$-$0.05, 0.28] & 0.06 (Venezuela)\newline 0.20 (Mexico) \\*
New resignation calls & Change & 0.13 & [$-$0.07, 0.29] & [$-$0.09, 0.26] & 0.06 (Costa Rica)\newline 0.18 (Brazil) \\*
\midrule
\multicolumn{6}{c}{\textit{Natural disaster}} \\*
\groupmidrule
EM-DAT natural disasters & Level & 0.22 & [0.01, 0.39] & [0.03, 0.43] & 0.16 (Brazil)\newline 0.28 (Venezuela) \\*
EM-DAT natural disasters & Change & 0.22 & [0.05, 0.39] & [0.09, 0.42] & 0.16 (Mexico)\newline 0.26 (Venezuela) \\*
EM-DAT major natural disasters & Level & 0.18 & [0.05, 0.36] & [0.04, 0.34] & 0.07 (Mexico)\newline 0.27 (Venezuela) \\*
EM-DAT major natural disasters & Change & 0.14 & [$-$0.05, 0.31] & [$-$0.06, 0.25] & 0.04 (Costa Rica)\newline 0.24 (Venezuela) \\*
Log(1 + EM-DAT deaths) & Level & 0.27 & [0.11, 0.41] & [0.14, 0.41] & 0.14 (Mexico)\newline 0.33 (Venezuela) \\*
Log(1 + EM-DAT deaths) & Change & 0.22 & [0.09, 0.34] & [0.08, 0.34] & 0.09 (Mexico)\newline 0.27 (Venezuela) \\
\end{longtable}
\interlinepenalty=10000 \justify{\footnotesize {\itshape Note.} Pooled Spearman coefficients of the matching measures for the corrected series (naïve for natural disaster), as in \hyperref[TAB5]{\textcolor{blue}{Table} \ref*{TAB5}}. The intervals come from moving-block bootstraps over years with blocks of three (primary) and of five, 500 draws each. The last column gives the lowest (first line) and highest (second line) pooled coefficient when one country is left out, with that country in parentheses.}\par\medskip
}

\clearpage
\subsection{Reporting Standard}
\label{secA.4}

\hyperref[TABA4]{\textcolor{blue}{Table} \ref*{TABA4}} maps the 19 requirements of the reporting standard proposed by \cite{GonzalezBustamante2026RDP} to the sections of this paper.

\begin{table}[H] \setstretch{1} \centering \footnotesize
  \caption{Application of the Report, Diagnose, Propagate Standard}
  \label{TABA4}
\begin{tabular}{@{}l>{\raggedright\arraybackslash}p{4.0cm}>{\raggedright\arraybackslash}p{11.0cm}@{}}
\\[-1.8ex] \toprule \\[-1.8ex]
Item & Requirement & Where it is met in this paper \\
\midrule
1.1 & Construct, unit, population, scheme & \hyperref[sec2]{\textcolor{blue}{Sections}~\ref*{sec2}}, \ref{sec3.1.1} and \ref{sec3.2.1}; \hyperref[TAB2]{\textcolor{blue}{Table} \ref*{TAB2}} \\
1.2 & Reference-label provenance & \hyperref[sec3.3.2]{\textcolor{blue}{Section}~\ref*{sec3.3.2}}: silver standard from the five other models (CWCD, leave-one-out); disagreement between models resolved by the consensus, or by the plurality vote for natural disasters (rule 2); no human labels \\
1.3 & Reference disagreement and imbalance & \hyperref[sec4.1]{\textcolor{blue}{Sections}~\ref*{sec4.1}} and \ref{sec4.2}: ordinal $\upalpha$, competences, positive counts, rule 2 for natural disasters; contamination unknown (subscription archive; not tested); prior knowledge of the documented episodes not assessed (\hyperref[sec5]{\textcolor{blue}{Section}~\ref*{sec5}}) \\
2.1 & Architecture, version, output mapping & \hyperref[sec3.2.2]{\textcolor{blue}{Section}~\ref*{sec3.2.2}} and \hyperref[TABA5]{\textcolor{blue}{Table} \ref*{TABA5}}: digests, quantisation, letter answers, invalid answers kept as invalid \\
2.2 & Training or fine-tuning & Not applicable: zero-shot models without fine-tuning \\
2.3 & Prompts and decoding & \hyperref[sec3.2.2]{\textcolor{blue}{Section}~\ref*{sec3.2.2}}, \hyperref[secA.1]{\textcolor{blue}{Appendix}~\ref*{secA.1}} and \hyperref[TABA5]{\textcolor{blue}{Table} \ref*{TABA5}}: prompts, hashes, temperature 0, context, output caps, answer modes \\
2.4 & Pipeline dependencies and adjudication & \hyperref[sec3.2.4]{\textcolor{blue}{Sections}~\ref*{sec3.2.4}}, \ref{sec3.3.3} and \ref{sec3.3.4}: relevance gate, rules 1--5, no human adjudication \\
3.1 & Execution provenance & \hyperref[sec3.1.2]{\textcolor{blue}{Sections}~\ref*{sec3.1.2}}, \ref{sec3.2.2} and \ref{sec3.3.2}, \hyperref[secA.1]{\textcolor{blue}{Appendix}~\ref*{secA.1}}: seed, sample keys, prompt hashes, CWCD version and settings, weight digests checked at the start and end of every run, invalid answers kept as invalid \\
3.2 & Run-to-run and prompt sensitivity & \hyperref[sec4.1]{\textcolor{blue}{Section}~\ref*{sec4.1}}, \hyperref[TAB3]{\textcolor{blue}{Tables} \ref*{TAB3}} and \ref{TABA6}: repeats, P1, P2, by item; the six models compared (\hyperref[FIG1]{\textcolor{blue}{Figure} \ref*{FIG1}}) \\
3.3 & Domain and temporal robustness & \hyperref[sec4.3]{\textcolor{blue}{Sections}~\ref*{sec4.3}}--\ref{sec4.5}: shares by country and year with page-level intervals; error rates by country not estimable with 60 pages per country \\
4.1 & Validation design & \hyperref[sec3.1.2]{\textcolor{blue}{Sections}~\ref*{sec3.1.2}} and \ref{sec3.2.4}, \hyperref[TAB4]{\textcolor{blue}{Table} \ref*{TAB4}}: disjoint development and test partitions, no refinement rounds (prompts unchanged after the development runs), stratified reference sample, positive counts, intervals \\
4.2 & Design weights and variance & \hyperref[sec3.1.2]{\textcolor{blue}{Sections}~\ref*{sec3.1.2}}, \ref{sec3.3.2} and \ref{sec3.3.3}: weights $N_h/n_h$, stratified and joint bootstraps \\
4.3 & Validation sample size & Not assessed: 240 reference pages, not sized against a required precision; \hyperref[TAB4]{\textcolor{blue}{Table} \ref*{TAB4}} reports the intervals obtained \\
4.4 & Calibration of probabilities & Not assessed: letter answers are used as hard codes; option probabilities enter only the consensus \\
4.5 & Abstention and coverage & Not applicable: no abstention; invalid answers reported in \hyperref[TAB3]{\textcolor{blue}{Table} \ref*{TAB3}} \\
4.6 & Error propagation to estimands & \hyperref[sec3.3.3]{\textcolor{blue}{Section}~\ref*{sec3.3.3}}: correction with joint intervals, rule 4, sensitivity to the reference (\hyperref[TABA8]{\textcolor{blue}{Table} \ref*{TABA8}}) \\
5.1 & Resources and runtime & \hyperref[sec3.2.2]{\textcolor{blue}{Section}~\ref*{sec3.2.2}} and \hyperref[TABA3]{\textcolor{blue}{Table} \ref*{TABA3}}: hardware, hours; no monetary cost beyond the workstation \\
5.2 & Energy boundaries and factors & \hyperref[secA.2]{\textcolor{blue}{Appendix}~\ref*{secA.2}}: CodeCarbon machine mode, Netherlands grid factor, GPU power sampling \\
5.3 & Resource variability and scaling & Not applicable: efficiency is not a claim of the paper \\
\bottomrule
\end{tabular}
\justify{\footnotesize {\itshape Note.} Requirements numbered as in the reporting standard of \cite{GonzalezBustamante2026RDP}.}
\end{table}

\clearpage
\subsection{Known-Episode Sources}
\label{secA.5}

Each episode in \hyperref[TAB6]{\textcolor{blue}{Table} \ref*{TAB6}} was checked against an encyclopaedic or news source, listed in \hyperref[TABA11]{\textcolor{blue}{Table} \ref*{TABA11}}.

\begin{table}[H] \setstretch{1} \centering \footnotesize \setlength{\tabcolsep}{4pt}
  \caption{Known Episodes and Their Sources}
  \label{TABA11}
\begin{tabular}{lll>{\raggedright\arraybackslash}p{7cm}l}
\\[-1.8ex] \toprule \\[-1.8ex]
Item & Country & Years & Episode & Source \\
\midrule
Protest & Brazil & 1992 & Fora Collor (caras-pintadas) protests & Wikipedia \\
Protest & Venezuela & 1989 & Caracazo riots and looting & Wikipedia \\
Protest & Costa Rica & 2000 & Combo ICE protests and strikes & Wikipedia \\
Protest & Brazil & 2013 & June 2013 protests & Wikipedia \\
Protest & Venezuela & 2017 & Anti-government protests during the constitutional crisis & Wikipedia \\
Economic crisis & Costa Rica & 1981--1982 & Debt crisis and suspension of external debt service & The World \\
Economic crisis & Mexico & 1982 & Debt crisis and payments moratorium & Wikipedia \\
Economic crisis & Brazil & 1989--1990 & Hyperinflation and Collor Plan & Wikipedia \\
Economic crisis & Mexico & 1994--1995 & Tequila crisis (peso devaluation and recession) & Wikipedia \\
Economic crisis & Venezuela & 2016--2018 & Economic collapse and hyperinflation & Wikipedia \\
Scandal & Brazil & 1992 & Collor corruption scandal and impeachment & Wikipedia \\
Scandal & Venezuela & 1993 & Carlos Andrés Pérez embezzlement case and removal & Wikipedia \\
Scandal & Brazil & 2005 & Mensalão vote-buying scandal & Wikipedia \\
Scandal & Brazil & 2014--2016 & Lava Jato (Petrobras) scandal & Wikipedia \\
Scandal & Mexico & 2014--2015 & Casa Blanca scandal & El Universal \\
Natural disaster & Mexico & 1985 & Mexico City earthquake & Wikipedia \\
Natural disaster & Costa Rica & 1991 & Limón earthquake & Wikipedia \\
Natural disaster & Venezuela & 1999 & Vargas tragedy (floods and debris flows) & Wikipedia \\
Natural disaster & Brazil & 2011 & Floods and landslides in the Rio de Janeiro mountain region & Wikipedia \\
Natural disaster & Mexico & 2017 & Puebla earthquake & Wikipedia \\
\bottomrule
\end{tabular}
\justify{\footnotesize {\itshape Note.} Each episode was checked against the source listed, accessed on 7 November 2026.}
\end{table}

\end{document}